\documentclass[11pt,letterpaper]{article}

\usepackage[utf8]{inputenc}
\usepackage[T1]{fontenc}
\usepackage{lmodern}
\usepackage[margin=1in]{geometry}
\usepackage{amsmath,amssymb}
\usepackage{graphicx}
\usepackage{booktabs}
\usepackage{tabularx}
\usepackage{array}
\usepackage{microtype}
\usepackage{enumitem}
\usepackage[numbers,sort&compress]{natbib}
\usepackage[colorlinks=true,linkcolor=blue,citecolor=blue,urlcolor=blue]{hyperref}

\title{Resource-Bounded Adaptive AI for Fraud Detection: Prevalence-Aware Retraining under Delayed Supervision}

\author{
  Balaji Kothandaraman \\
  Amazon.com \\
  \texttt{kkbalaji@amazon.com}
}

\date{}

\begin{document}

\maketitle

\begin{abstract}
Resource-bounded adaptive AI systems must decide whether to retain or retrain deployed predictors using delayed and potentially misleading feedback. We study this decision with LightGBM in chronological replays of two synthetic fraud benchmarks: 1,000,000 Bank Account Fraud (BAF) applications and 1,754,155 Fraud Detection Handbook (FDH) transactions. A fixed-reference average precision (AP) trigger does not appear to update in the BAF replays; a ROC-AUC trigger can exhaust its budget even without outages. Standardizing AP to validation prevalence reveals 22 masked flags in 60 eligible feedback events and triggers in 17 of 24 first-update paths versus zero for raw AP, under the zero- and one-block label delays tested. We compare a prevalence- and availability-aware retraining heuristic (PAAR) with fixed schedules, performance triggers and ablations under a one-update allowance. At zero and one additional label-delay block, PAAR retains 98.94\% and 98.03\% of fixed block-5 AP on BAF with 15.38\% and 71.79\% fewer updates. On FDH the corresponding values are 95.52\% and 95.55\% AP retention and 53.85\% and 69.23\% fewer updates; PAAR selects the same schedules as availability-ready. In a retrospective cost grid using simplified AP-deficit proxies, PAAR ranks first in only one of 20 settings, with a utility difference sensitive to scenario weighting. The proxies are not implementations of published optimizers. Within this one-update, monthly-decision replay, fixed early retraining or no update is often at least as good as a feedback-triggered alternative, which does not establish that fixed schedules are generally preferable. The findings characterize failure modes of bounded adaptive decisions, not universal controller superiority. BAF follow-ups are exploratory; FDH tests frozen logic on a separate synthetic benchmark.

\end{abstract}


\section{Introduction}

A fraud detection system is useful only insofar as its risk scores remain useful for future applications. In a changing environment, a previously effective classifier may become less discriminative, the fraction of fraudulent applications may change, or upstream features may become unavailable \cite{ref1}. Yet a new model requires labeled observations, computation, and operational effort. A system that updates at every opportunity may waste resources; a system that waits for evidence of degradation may respond too late or fail to respond at all. These competing pressures may be particularly relevant for account-opening fraud, where positive outcomes are rare and confirmation may arrive after scoring \cite{ref2,ref3}.

We formulate model maintenance as a sequential, resource-bounded decision problem: a controller must retain a deployed predictor or spend its limited update allowance on a replacement, using only information observable at each decision boundary. Delayed supervision restricts the available evidence, and spending the single update prevents later intervention. This separates the meta-level decision from the underlying classification algorithm. The idea is related to resource-sensitive metareasoning \cite{ref4,ref5}, but the controller evaluated here is a deterministic heuristic, not an optimal value-of-computation solver, reinforcement learning agent or novel classifier. Its effectiveness must be measured against simple schedules with the same update allowance.

The empirical question is whether an observable performance signal can allocate model updates usefully under delayed supervision. We use the public BAF temporal benchmark \cite{ref19}, also studied in bank-account fraud detection \cite{ref6}, identical initial classifiers and explicit restrictions on which labels may be used at each decision boundary. First, we compare AP-based adaptive maintenance with periodic, rolling and static alternatives. After observing that the AP controller does not update, we conduct three explicitly exploratory follow-ups: controlled feature unavailability (E09), alternative feedback signals (E10), and a variable-onset timing study with all feasible one-update schedules (E11). We retain the original results; the follow-ups are not independent confirmation.

The original study and its first exploratory extensions investigate six of the nine questions examined here: (RQ1) how static ranking quality changes across future months; (RQ2) whether performance-triggered updates provide competitive ranking quality at lower maintenance cost; (RQ3) how additional label delay changes the comparison; (RQ4) whether feedback-driven timing outperforms a fixed schedule under a one-update allowance; and (RQ5) whether the choice of monitoring signal changes the controller's behavior under controlled input degradation. RQ5 arose from the original results. RQ6 asks whether an availability-aware rule can selectively allocate a single update under varying outage duration and onset, and how its predictive regret and resource use compare with all feasible fixed schedules. RQ5 and RQ6 are exploratory, not independent preregistered hypotheses.

The contributions are (i) a chronological replay protocol separating scoring, observation, and label eligibility; (ii) an empirical characterization of inactive raw average precision (AP) and non-outage-specific area-under-the-curve (AUC) triggers, including a fixed-prevalence analysis of archived scores; (iii) a prevalence- and availability-aware one-update heuristic (PAAR), evaluated with component ablations, the complete finite set of eligible update schedules, and a retrospective oracle on two synthetic benchmarks; and (iv) a cost-sensitivity analysis of predictive regret versus update conservation, including simplified cost-threshold comparators. The contribution appears to reside in the controlled comparison and analysis of a bounded meta-level decision, not a novel classifier, optimal planner, first adaptive fraud detector or production-ready system. We extend this analysis with three questions: RQ7 asks whether fixed-prevalence AP exposes masked degradation in archived scores (E12); RQ8 asks whether a standardized-performance trigger and regime-compatibility gate provide complementary value (E13); RQ9 asks whether this frozen rule transfers to a different synthetic temporal benchmark (E14). E15 adds a post-hoc cost sensitivity comparison under common information and budget constraints. The primary new evidence appears to lie in the interaction among monitoring, label readiness, and update timing, including counterexamples to adaptive superiority within this protocol.

\section{Related work}

\subsection{Temporal change and monitoring}

Concept drift adaptation concerns learning when the statistical relationship between inputs and outcomes evolves \cite{ref7}. Distribution monitoring can also identify changes in input characteristics without using labels \cite{ref8,ref9}. Performance-aware detectors instead focus on changes in a deployed predictor's quality \cite{ref10}. These are related but distinct objectives: a change in the input distribution need not imply a change in conditional fraud risk, and a performance change need not identify a unique cause. The replay examines descriptive distribution diagnostics, supervised feedback and, in E11, a direct feature-availability signal.

\subsection{Fraud detection with delayed supervision}

Dal Pozzolo et al. investigate fraud detection with concept drift and delayed supervisory information \cite{ref11}, and emphasize realistic verification latency and evaluation protocols \cite{ref12}. These studies predate the present work and establish the importance of separating predictions from label acquisition. Continual fraud learning also entails a stability--plasticity trade-off: recent data may improve adaptation while forgetting earlier patterns can be harmful \cite{ref13}. The expanding and rolling training windows in the present study may serve as simple alternatives in that tradition. Unlike selective investigator-feedback models, our protocol assumes eventual access to all outcomes at specified monthly boundaries; it is a controlled comparison rather than a realistic model of investigation capacity. Simonetto et al. \cite{ref14} investigate the effect of industrial delays between drift detection and model deployment in financial systems; Sethi et al. \cite{ref15} study proactive degradation detection for financial fraud with delayed outcomes. Both therefore address delay-aware maintenance directly, so substantial prior art exists for the topic; what differs here is the object of comparison rather than the subject. The narrower comparison concerns one-use update timing across temporary and persistent input missingness, with a complete finite schedule baseline and explicit predictive regret. The present study does not claim that delayed-feedback adaptation or proactive monitoring is new.

\subsection{Resource-sensitive maintenance and evaluation}

The decision-theoretic literature on metareasoning relates computational actions to their expected benefit \cite{ref4}. Our retain/retrain formulation is inspired by that distinction, but uses an observed metric threshold rather than predicting the value of a future fit. Average precision (AP) is the primary endpoint because the precision--recall trade-off is relevant when positive outcomes are rare \cite{ref16,ref17}. This choice is application-motivated, not a claim that AP is universally superior to ROC-AUC. AP depends on prevalence and score ranking and is not a direct estimate of investigation cost, calibrated risk or precision at a specific operating threshold. The area under the receiver operating characteristic curve (ROC-AUC) summarizes overall ranking discrimination and is complementary; neither metric alone determines operational utility. LightGBM \cite{ref18} provides an efficient tabular predictor held constant across the comparison. The BAF dataset \cite{ref19} may offer temporal and class-imbalance characteristics appropriate for this bounded evaluation. The gap addressed is empirical: the behavior of these inexpensive feedback policies under delayed monthly outcomes and equal update budgets, not a claim of an exhaustive literature search or unprecedented combination of concepts.

Mahadevan and Mathioudakis \cite{ref20} formulate retraining as a trade-off between model staleness and update costs and develop the CARA online algorithm, evaluated against an offline optimum. Regol et al. \cite{ref21} use uncertainty-aware forecasts of future predictive performance to decide when retraining is worthwhile, including sensitivity to different cost ratios. Dasari, in a 2026 preprint, compares periodic and reactive refresh policies under finite retraining budgets and training-plus-deployment latency \cite{ref22}, documenting conditions in which reactive policies fail to improve on simpler schedules. Thus, resource-constrained retraining, retrospective optimal baselines, and the limitations of reactive updates appear to be established research topics.

Our study addresses a narrower empirical question: how delayed outcome availability and simulated temporary or persistent feature outages interact with a single-update allowance in synthetic account-opening fraud data. The four feasible schedules for this short replay are exhausted, and an availability-and-label-readiness rule is compared with fixed schedules and performance triggers. Unlike the cost-optimizing or predictive methods in \cite{ref20} and \cite{ref21}, our rule does not estimate future utility; unlike \cite{ref22}, the delay here represents label eligibility rather than training and deployment latency. These studies are contextual comparisons, not implemented experimental baselines. The contribution appears to be the observed, conditional trade-off between predictive regret and update conservation in this protocol, not a new general retraining optimizer or a claim of priority over earlier work. Casimiro et al. \cite{ref23} use probabilistic model checking to reason about adaptation costs and benefits in a fraud detection system; our heuristic does not predict adaptation utility or implement their system. Siblini et al. \cite{ref24} and Brabec et al. \cite{ref25} establish fixed-prevalence precision-based evaluation; that existing standardization is applied to delayed-feedback retraining decisions, without implying a new metric. E15 evaluates only simplified AP-deficit threshold proxies motivated by \cite{ref20}, not its query-weighted cost matrix, learned thresholds or full algorithm. The empirical comparison is restricted to the policies explicitly implemented here. The CARA method optimizes a data/query-dependent cost trade-off \cite{ref20}, whereas the uncertainty-aware method in \cite{ref21} forecasts future performance. The archives do not contain their required cost or forecasting inputs. Adapting these methods to delayed supervision and a one-fit cap would require explicit protocol choices and a separate evaluation; no ranking against PAAR is attempted.

\section{Dataset and temporal replay}

\subsection{Benchmark and feature handling}

The BAF suite was generated from an anonymized bank-account-opening fraud dataset using synthetic tabular data generation \cite{ref19}. We use only its Base CSV, containing 1,000,000 applications, 32 columns, 11,029 positive outcomes (1.1029\%) and 988,971 negative outcomes. The task is account-opening fraud classification rather than card-transaction classification. The recorded audit found no exact duplicate records and no feature-tuple hashes shared across months; the SHA-256 digest of the 213,427,735-byte input is recorded in Appendix A and matches all four run manifests. The dataset's temporal index comprises months 0--7; no actual label-confirmation timestamps are supplied by the experiment.

The target \texttt{fraud\_bool} and temporal index month are excluded from predictors. The implementation excludes \texttt{device\_fraud\_count} conservatively because the feature is outcome-related, as well as any \texttt{row\_id} field (the original CSV has no such predictor). The excluded device fraud count has only one distinct value in this benchmark. The resulting predictor set comprises 29 inputs. Object/string/categorical columns are encoded using categories learned from the eligible fitting rows; unseen categories become missing. Existing numerical sentinel values are preserved; no oversampling, class reweighting or normalization is applied. Missing values introduced by the stress test are handled natively by LightGBM \cite{ref26}. Retained engineered inputs, including the risk score and historical counts, are treated as available at application scoring time under the benchmark assumption. The split and exclusion checks do not independently establish the upstream causal provenance of every feature. The official datasheet \cite{ref27} describes credit risk score as an internal application risk score, proposed credit limit as an applicant-related proposed limit, and velocity features as historical application aggregates. It also defines \texttt{days\_since\_request} relative to the application and describes the duration of a banking session. These descriptions support interpretation but do not specify the exact original extraction boundary, fitting history of the risk score, or point-in-time construction of every feature. The study should therefore be interpreted as concerning retrospective benchmark scoring, rather than certified application-time prediction. The datasheet also describes selection bias and delayed label maturity; the replay delays are modeled rather than recorded.

\begin{table}[htbp]
  \centering
  \small
  \caption{Observed sample composition and chronological split.}
  \begin{tabular}{rrrrl}
    \toprule
    \textbf{Month} & \textbf{Applications} & \textbf{Fraud cases} & \textbf{Prevalence (\%)} & \textbf{Role} \\
    \midrule
    0 & 132,440 & 1,500 & 1.133 & Fit \\
    1 & 127,620 & 1,198 & 0.939 & Fit \\
    2 & 136,979 & 1,198 & 0.875 & Fit \\
    3 & 150,936 & 1,392 & 0.922 & Validation \\
    4 & 127,691 & 1,452 & 1.137 & Deployment \\
    5 & 119,323 & 1,411 & 1.183 & Deployment \\
    6 & 108,168 & 1,450 & 1.341 & Deployment \\
    7 & 96,843 & 1,428 & 1.475 & Deployment \\
    \bottomrule
  \end{tabular}
\end{table}

\begin{figure}[htbp]
  \centering
  \includegraphics[width=0.92\linewidth]{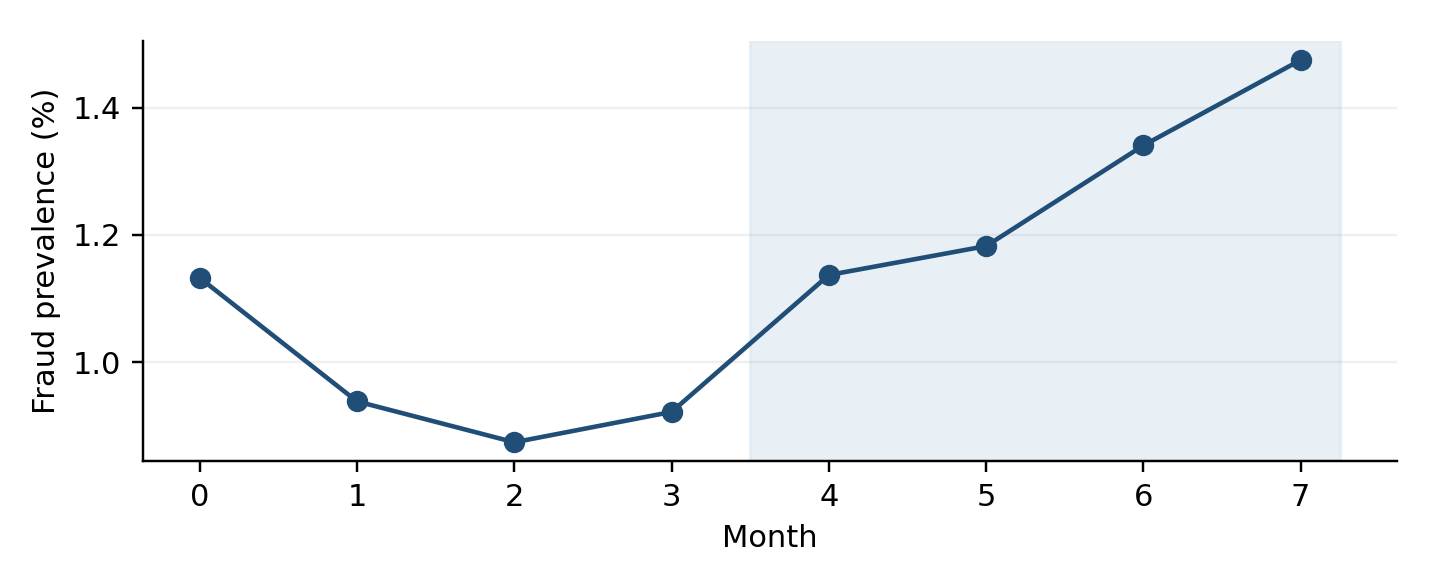}
  \caption{Observed monthly fraud prevalence. Shaded region denotes deployment months. The increase in prevalence after validation may be relevant to the interpretation of AP.}
  \label{fig:fig1}
\end{figure}

\subsection{Label eligibility and scoring}

Let ${D}_{s}={({x}_{i},{y}_{i}):{m}_{i}=s}$ denote applications in month $s$, with ${y}_{i}\in \{0,1\}$. Fit an initial model ${f}^{(0)}$ on ${D}_{0},{D}_{1},{D}_{2}$ and select its reference metrics and decision threshold using ${D}_{3}$. For deployment months $t\in \{4,5,6,7\}$, all policies share the same initial model for a given seed. Development labels are assumed available before deployment. For a deployment month $s\ge 4$, labels become eligible at the start of month $t$ precisely when

\begin{equation}
  s+1+d\le t,d\in \{0,1\}. \label{eq:eq1}
\end{equation}

The eligible history is

\begin{equation}
  {E}_{t}(d)=\{0,1,2,3\}\cup \{s:4\le s<t,s+1+d\le t\}. \label{eq:eq2}
\end{equation}

A model update may use only these labeled months. At the beginning of $t$, the controller monitors the latest newly eligible deployment batch, if any, by comparing its originally issued scores with its now available outcomes. If it requests an update, a replacement is fitted before scoring ${D}_{t}$. Otherwise the previous model scores ${D}_{t}$. Predictions are stored unchanged, so later monitoring cannot use retrospectively improved predictions. The current month's labels are not inputs to its decision or score. Retrospective metrics are computed only after replay. Under $d=0$, feedback from M4, M5, and M6 can influence M5, M6 and M7; under $d=1$, M4 and M5 can influence M6 and M7. M7 outcomes cannot influence any evaluated prediction. The delay is best interpreted as a simulated additional month relative to next-boundary feedback, rather than as an observed verification time.

\section{Resource-bounded maintenance policies}

\subsection{Decision problem}

At each boundary the observed state comprises the current model version, eligible labeled history, newly matured feedback metrics, remaining update allowance ${b}_{t}$, and (in E11) batch-level availability summaries. Future data and outcomes are not observed by a deployable policy. Let ${a}_{t}\in \{0,1\}$ denote RETAIN or RETRAIN, respectively. For a one-update policy,

\begin{equation}
  {b}_{4}=1,{b}_{t+1}={b}_{t}-{a}_{t},0\le {a}_{t}\le {b}_{t}. \label{eq:eq3}
\end{equation}

A retrospective decision objective can be expressed as maximizing mean monthly AP subject to $\sum_{t=5}^{7}{a}_{t}\le B$, where $B=1$ for the one-update policies. Here $B$ counts permitted fits after initialization, not seconds or money, and the mean is taken over the four deployment months M4--M7. For clarity, the retrospective objective is $\max_{{a}_{5},{a}_{6},{a}_{7}}\frac{1}{4}\sum_{t=4}^{7} A{P}_{t}$ under that budget. An alternative scalarization would subtract a weighted maintenance cost from AP. Neither objective is solved prospectively here: the future benefit of a fit may be unknown at decision time. E11 evaluates both predictive regret and a retrospective update-cost sensitivity without optimizing a policy on test outcomes. The evaluated policies are fixed heuristics, and the objective explains the comparison rather than implying that the controller optimizes it. The budget counts fits, not seconds; time and processed rows are measured separately because fits can differ in cost.

\subsection{Original policies and equal-budget comparator}

The static policy never updates. Expanding-window periodic retraining fits from scratch at each boundary M5--M7 using all eligible months. Rolling retraining uses the most recent three eligible months. Both may fit at M5 under $d=1$ because M3 is already eligible but was not part of the initial fit. Hence periodic is not contingent on newly matured deployment feedback. AP-triggered policies retain until a newly matured cohort has AP below $(1-\delta ){A}_{0}$, where ${A}_{0}$ is M3 AP and $\delta$ is 0.10 (primary), 0.05 or 0.15 (sensitivity). When no valid newly matured feedback exists, the AP-triggered policy retains; the fixed-budget policy updates once at M6 irrespective of performance, the budget AP policy uses the same 10\% rule with one update allowed. All policies skip a requested fit if the selected training history is unchanged, and no policy updates before M4 scoring.

\subsection{Exploratory alternative feedback signals (E10)}

The AP criterion can be affected by fraud prevalence \cite{ref25}. At a given score threshold, precision is related to true-positive rate (TPR), false-positive rate (FPR) and prevalence $\pi$ by

\begin{equation}
  \mathrm{Precision}=\frac{\pi \mathrm{TPR}}{\pi \mathrm{TPR}+(1-\pi )\mathrm{FPR}}. \label{eq:eq4}
\end{equation}

Thus a higher prevalence can raise precision at unchanged conditional discrimination. AP integrates precision across recall increments \cite{ref28}; the same baseline AP floor may therefore be crossed later than a degradation in ranking discrimination. This is a plausible explanation, not a causal attribution to prevalence alone. ROC-AUC instead measures the probability that a random positive outranks a random negative (half credit for ties) \cite{ref29}; it is invariant to changes in class proportions when the class-conditional score distributions are held fixed \cite{ref30}. It can still change with cohort composition, noise, or true discrimination. For fixed class-conditional score distributions, increasing prevalence raises precision at a given threshold when both TPR and FPR are positive. Across real cohorts, however, prevalence and conditional score distributions may change jointly. Thus, a higher raw AP alone may provide neither evidence of improved discrimination nor evidence of prevalence-driven masking.

E10 calibrates an AUC floor on the original M3 validation cohort separately for each seed. Let ${U}_{0}$ be M3 AUC and ${q}_{.05}$ the fifth percentile from 200 stratified bootstrap resamples of the validation scores, resampling positives and negatives separately with replacement. The floor is

\begin{equation}
  {L}_{U}=\min({q}_{.05},{U}_{0}-0.01). \label{eq:eq5}
\end{equation}

A budget AUC controller updates if the latest newly matured cohort has ${U}_{s}<{L}_{U}$ and the allowance remains; budget OR updates if this condition or ${A}_{s}<0.90{A}_{0}$ holds. Because the second term is the smaller of the two in every seed (Table 6), the floor equals ${U}_{0}-0.01$ and does not depend on the bootstrap quantile, so the resample count alone does not move the trigger threshold. The floor is a heuristic, not a sequential significance test or a validated false-alarm rate. The metric and rule were selected after inspecting E09, even though their numerical calibration uses development data only. This distinction may help prevent E10 from being treated as an independent test of a prespecified discovery.

\begin{table}[htbp]
  \centering
  \small
  \caption{Maintenance policies. The 3-update cap arises from the three post-initialization boundaries; the one-update cap is explicit. AP sensitivity variants use the same algorithm with different tolerances.}
  \begin{tabular}{lllr}
    \toprule
    \textbf{Policy} & \textbf{Rule after M4} & \textbf{Training months} & \textbf{Update cap} \\
    \midrule
    Static & Retain & 0--2 & 0 \\
    Periodic & Every boundary & All eligible & 3 \\
    Rolling & Every boundary & Last 3 eligible & 3 \\
    AP-triggered & AP below reference floor & All eligible & 3 \\
    Fixed M6 & Update at M6 & All eligible & 1 \\
    Budget AP & AP below reference floor & All eligible & 1 \\
    Budget AUC & AUC below floor & All eligible & 1 \\
    Budget OR & AP or AUC below floor & All eligible & 1 \\
    \bottomrule
  \end{tabular}
\end{table}

The replay algorithm is as follows:

\begin{enumerate}[leftmargin=*]
  \item Fit and freeze the common initial model using M0--M2; compute reference metrics and the frozen alert threshold on M3.
  \item At each deployment boundary, construct the eligible label dictionary using (1), identify newly matured score batches, and compute the monitoring metrics from original scores.
  \item Apply the policy and budget; if a new eligible training history is requested, fit a fresh model and decrement the finite allowance.
  \item Score the current batch using the selected model, record the immutable scores and model version, and log the feedback month, action, reason, eligible history, training history, and measured durations.
  \item After the replay, join predictions with retrospective labels for evaluation.
\end{enumerate}

\subsection{Availability-aware update timing and retrospective oracle (E11)}

A single available fit may constitute an irreversible resource-allocation decision across the evaluation horizon. Let ${z}_{t}$ be the fraction of applications in batch $t$ for which at least one of the five monitored features is NaN. Define ${L}_{z}={z}_{3}+0.10$, using the development cohort only. The recorded 0.10 is the margin added to ${z}_{3}$, not ${z}_{3}$ itself, so the threshold is seed-specific; the margin was set by hand and no sensitivity analysis of it was run. At decision boundary $t$, the latest newly eligible deployment cohort is $h=t-1-d$. The availability-ready policy spends its single update at the first $t\in \{5,6,7\}$ satisfying

\begin{equation}
  {b}_{t}=1,h\ge 4,{z}_{t}>{L}_{z},{z}_{h}>{L}_{z}. \label{eq:eq6}
\end{equation}

Otherwise it retains. This rule uses current covariates before batch scoring and historical covariate summaries; it does not observe current outcomes, the injected mask or the scenario's onset/duration label. The historical cohort is selected by label eligibility, not simply calendar adjacency. Thus, the rule is intended to assess whether missingness is still present and a labeled affected cohort is available for retraining. It does not infer future persistence or estimate the causal benefit of fitting. As a practical limitation, observing the whole current batch before scoring is an assumption specific to batch deployment.

With at most one fit and no update before M4, the feasible schedule set is $S=\{\emptyset, 5, 6, 7\}$. Let ${J}_{c,s,d}(u)$ be mean AP over M4--M7 for schedule $u$, scenario $c$, seed $s$, and delay $d$. Retrospective schedule regret for a policy selecting ${u}_{\pi }$ is

\begin{equation}
  {R}_{c,s,d}(\pi )=\max_{u\in S}{J}_{c,s,d}(u)-{J}_{c,s,d}({u}_{\pi }). \label{eq:eq7}
\end{equation}

This oracle is a hindsight reference, not a deployable policy; it uses future outcomes only for evaluation. All four schedules are fitted using eligible training cohorts, then their paths are cached. Since each adaptive policy can update at most once, its decision before its first update can be reconstructed from the initial model's issued predictions and eligible outcomes (or the availability signals). Its selected path is exactly one of the four cached schedules. Cached fit durations are the costs of the selected schedule, not end-to-end execution times for the controller. The remaining E11 comparators comprise fixed M5, M6, and M7 schedules, a static policy, and one-update AP and AUC policies. The best constant schedule is chosen retrospectively as the one with the highest mean AP across the entire scenario grid, so it is a hindsight benchmark that is optimistic by construction; it is not tuned on a separate development set and is not a deployable competitor.

\section{Experimental design}

\subsection{Original study (E01--E08)}

E01 audits the data and computes descriptive population stability index (PSI) for five numerical features (credit risk score, name/email similarity, 24-hour velocity, income and session length), using training quantile bins, a nonfinite-value bin and smoothing of ${10}^{-6}$. PSI is a marginal distribution diagnostic, not a test of concept drift \cite{ref31}. E02 fits the initial model; E03 evaluates the static model across months; E04 compares the core four policies; E05 varies delay; E06 records maintenance overhead; E07 varies AP tolerance; E08 contrasts fixed versus feedback-driven one-update policies. The original matrix contains eight policies (counting AP sensitivity variants), two delays and three seeds, totaling 48 paths and 192 monthly metric records.

The common LightGBM GBDT \cite{ref18} uses binary objective, 300 estimators, learning rate 0.05, 31 leaves, unrestricted maximum depth, minimum 50 samples per leaf, row and column subsampling 0.8 (row subsample frequency 1), L1 regularization 0.1, L2 regularization 1.0, deterministic and forced column-wise settings, and four threads. Seeds are 42, 123 and 2026. Hyperparameters are held fixed across the study. Runs used Kaggle CPU notebooks: the original manifest records Python 3.13.18, LightGBM 4.6.0, scikit-learn 1.6.1, pandas 2.3.3, NumPy 2.1.3, Matplotlib 3.10.0, four logical CPUs, Intel Xeon 2.20 GHz and approximately 33.66 GB RAM. Follow-up manifests report the same core package versions; exact hardware identity across sessions is not established. Timing comparisons are made within a stage.

\subsection{Controlled feature-unavailability stress (E09)}

To test the inactive AP controller under input degradation, missingness is introduced beginning in M5. The five highest-gain numerical predictors of the initial seed-42 model are credit risk score, name/email similarity, current address months, intended balance amount, and days since request (exact column identifiers are recorded in the manifests). Ranking uses training model gain, with alphabetical tie-breaking; no deployment labels are used for feature selection. In each of M5--M7, a deterministic permutation generated from seed 9017 and month selects the first $\lfloor h{n}_{s}\rfloor$ rows, where $h\in \{0,0.1,0.3,0.5\}$ and ${n}_{s}$ is that month's size. The selected rows have all five features set to NaN, and masks are nested across severities and identical across policies, delays and model seeds. No labels are changed. Eligible corrupted observations remain corrupted when used for retraining. M4 and development data are clean. This experiment is intended to simulate input unavailability, not an attack, genuine conditional concept drift or observed operational outages. It comprises 5 policies $\times$ 4 severities $\times$ 2 delays $\times$ 3 seeds = 120 paths (480 monthly records).

\subsection{Alternative decision signals (E10)}

E10 retains the E09 stress masks, dataset, hyperparameters and five policies and adds budget AUC and budget OR. The seven-policy matrix yields 168 paths (672 monthly records). E01--E10 together produce 336 policy paths and 1,344 monthly records. E11 adds 546 paths and 2,184 monthly records (882 and 3,528 in total). These counts include overlapping and cached evaluations on the same data and are not counts of independent datasets, unique fits or temporal replications. All E09/E10 comparisons of primary AP use M5--M7, whereas E01--E08 use M4--M7. Update counts and timing cover M4--M7 in every stage. The 0\% stress control thus has a different averaging window from the original main table.

\subsection{Variable timing and persistence (E11)}

Following inspection of E10, E11 was designed. The scenario grid consists of one clean control and twelve scenarios formed by onset month (4, 5 or 6), severity (30\% or 50\% of rows) and duration (one month or persistent through M7). The same five training-selected features and deterministic mask construction are retained. Although training months 0--3 remain clean, future eligible corrupted cohorts are used as observed. Each scenario is crossed with three seeds and two delays. Seven policies are evaluated in each of the 78 scenario/seed/delay combinations, yielding 546 policy paths and 2,184 monthly records. Every E11 path is averaged over M4--M7, not the E09/E10 M5--M7 window. The retrospective oracle chooses among no update, M5, M6 and M7 separately for each combination. The reported averages reflect equal weighting of the scenario grid and seeds, rather than weighting by the frequency of outages in actual production.

\subsection{Prevalence standardization and first-update replay (E12)}

For a labeled cohort $h$ with observed prevalence ${\pi }_{h}$ and fixed M3 reference ${\pi }_{0}$, assign weights ${w}_{+}={\pi }_{0}/{\pi }_{h}$ and ${w}_{-}=(1-{\pi }_{0})/(1-{\pi }_{h})$ to positive and negative records, respectively. Weighted precision at each score threshold equals the precision in Eq. (4) evaluated at ${\pi }_{0}$ with the empirical TPR and FPR of cohort $h$. Weighted AP (sAP) uses the same non-interpolated recall increments as AP; equal weights within each class preserve recall. This may be viewed as an application of existing prior-standardized evaluation \cite{ref24,ref25}, not probability calibration. It changes the class mixture while retaining the empirical class-conditional score distributions within each cohort. It does not, by itself, identify the cause of changes in those distributions across cohorts, and the metric choice is itself contested: ROC-AUC is invariant to class imbalance when the score distributions are unchanged \cite{ref30}, so a gap between raw and standardized AP reflects the precision-based metric under a chosen reference prevalence rather than a change in ranking. More explicitly, let $A_t(p)$ denote AP on cohort t with class weights chosen to target prevalence p. The identity $A_t(p_t) - A_3(p_3) = [A_t(p_t) - A_t(p_3)] + [A_t(p_3) - A_3(p_3)]$ is an arithmetic contrast using the current cohort as the reference for reweighting. It is not a unique or causal decomposition of temporal change: holding the earlier cohort fixed instead can yield different component magnitudes because prevalence and class-conditional score distributions interact nonlinearly. Standardization removes the direct class-mixture difference for the chosen reference but cannot recover the counterfactual outcomes or isolate why the score distributions changed.

E12 computes raw and standardized AP for all 168 E10 score files (672 monthly records; 72 unique score-file digests), verifies raw AP and ROC-AUC against the archive (1,344 comparisons), and matches all score-file digests to the full E10 verification report. The primary first-trigger replay uses the static paths only (four severities, three seeds and two label delays; 24 paths). At the 10\% relative-decline threshold, a masked flag is defined as sAP below 90\% of the M3 reference AP while raw AP is not below that threshold. All eligible feedback events are counted independently of whether a hypothetical first trigger has already occurred; sensitivity thresholds of 5\% and 15\% are also archived. This is a fixed-score monitoring experiment, not a demonstration that retraining on the resulting dates is beneficial.

\subsection{PAAR and component ablation (E13)}

The prevalence- and availability-aware retraining (PAAR) heuristic uses the latest newly mature cohort $h=t-1-d$ only when $h\ge 4$, with one update allowed at $t\in \{5,6,7\}$. Let ${z}_{t}$ be the fraction of rows with any missing value among the five stressed features, and ${L}_{z}={z}_{3}+0.10$. The decision is

\begin{equation}
  {a}_{t}=\mathbb{I}\{{b}_{t}=1,h\ge 4,sA{P}_{h}<0.9A{P}_{3},1({z}_{t}>{L}_{z})=1({z}_{h}>{L}_{z})\} \label{eq:eq8}
\end{equation}

The compatibility gate permits both clean-to-clean and outage-to-outage updates; it differs from E11's requirement that both cohorts exhibit elevated missingness. It neither forecasts persistence nor estimates the benefit of a fit. Because current-batch feature availability is visible before scoring, no current labels enter the decision. E13 retains the E11 scenario grid, recreates only the three initial BAF models and verifies 1,872 static metric comparisons and 234 earlier adaptive decisions before reusing the cached fixed-schedule outcomes. Eleven policies are evaluated: static, fixed M5/M6/M7, raw AP, ROC-AUC, availability-ready, standardized AP alone, raw AP with compatibility, ROC-AUC with compatibility, and PAAR. This yields 858 policy paths and 3,432 monthly metric records; these are not new independent BAF replications or independently refitted post-update models. Throughout E11--E15, availability-ready means both the current batch and newly mature cohort exceed the missingness floor; compatible means their binary above-floor indicators agree (including two clean cohorts). Raw-AP-compatible and AUC-compatible add the compatibility gate to their corresponding performance trigger. PAAR adds that gate to standardized AP. All adaptive one-update rules retain in the absence of eligible feedback or after the budget is exhausted. Fixed schedules spend their single update at the named boundary irrespective of newly mature feedback, using eligible training history.

\subsection{Separate benchmark transfer (E14)}

The FDH raw simulated transaction benchmark \cite{ref32} contains 1,754,155 transactions, including 14,681 fraud labels, across 183 days (1 April--30 September 2018). The code pins the official source repository at commit 6e67dbd0a3bfe0d7ec33abc4bce5f37cd4ff0d6a and records the SHA-256 digest of each daily file. Eight chronological blocks have boundaries at $\lfloor 183j/8\rfloor$ days for $j=0,\dots ,8$; indices 0--2 train the initial model, block 3 calibrates the reference, and blocks 4--7 form deployment. Each block spans 22--23 days; additional label delay is measured in blocks rather than calendar months. The same eligibility, update budget, model hyperparameters, seeds, scenario grid, and decision logic are used, with dataset-specific validation calibration only. FDH uses eight predictors: transaction amount, sine/cosine of time of day, weekend indicator, and prior-day count and average amount for each customer and terminal. Historical aggregates exclude the entire current day and use no outcome labels or fraud-scenario fields. For the scoring-table outage, five features (amount and the four aggregates) are masked together using nested deterministic row masks. Accordingly, this should not be interpreted as a simulation of raw-history ingestion loss. E14 evaluates 858 paths (3,432 block records), using 69 unique cached fits across three seeds. No test-label tuning of PAAR is performed; the protocol is a separate synthetic benchmark test, not a real-world validation or a preregistered trial.

\subsection{Cost-threshold proxy comparison (E15)}

The published CARA variants \cite{ref20} use a query-dependent staleness cost and optimize decision parameters on offline data. The materials examined here are aggregate and per-path outputs---monthly metric tables, decision records, update counts, fit times and manifests---so they contain neither query-level records nor the method's fitted decision parameters; the query-level cost and similarity inputs that CARA requires are therefore unavailable, a limitation of the materials rather than of the method. We therefore implement transparent, adapted instantaneous and cumulative threshold proxies rather than claim to reproduce CARA. For either raw AP or sAP, define the nonnegative mature-cohort deficit ${\delta }_{h}=\max(0,A{P}_{3}-{Q}_{h})/4$. At each eligible decision, the instantaneous proxy updates if ${\delta }_{h}\ge \lambda$; the cumulative proxy updates if the sum of the eligible deficits since deployment reaches $\lambda$. Each uses the same one-update budget and no current or future labels. The denominator four scales each block deficit to the equal-weight deployment horizon; the deficit should not be interpreted as an estimate of counterfactual retraining benefit. The cost grid $\lambda \in \{0.0025,0.005,0.01,0.02,0.04\}$ is an exploratory AP-equivalent sensitivity range, not a calibrated monetary cost or a tuned threshold. All 11 existing policies and four proxies are compared under ${V}_{\lambda }=\overline{\mathrm{AP}}-\lambda a$, against the cost-aware retrospective oracle over the four cached schedules. This generates 11,700 dataset/scenario/seed/delay/cost/policy records, not new model training or independent test observations. PAAR is unchanged across costs; the proxies explicitly respond to the chosen cost. Neither full CARA nor the methods in \cite{ref21,ref23} is experimentally reproduced.

\subsection{Metrics and uncertainty}

Average precision (AP) is the primary ranking metric, computed as $\sum_{k} ({R}_{k}-{R}_{k-1}){P}_{k}$ at ordered score thresholds, not trapezoidal precision--recall area under the curve (PR-AUC) \cite{ref28}. Secondary metrics are receiver operating characteristic area under the curve (ROC-AUC), precision, recall, false-positive rate (FPR), and recall among the top $\lceil 0.01{n}_{t}\rceil$ scores (ties broken by original row index). The operational threshold is the lowest observed M3 score with at most 5\% of validation negatives at or above it, then frozen per seed for all future models and policies; realized FPR can vary. AP, AUC, and threshold metrics are first averaged equally over the designated months within each seed, then equally across seeds. This equal-weight aggregation differs from pooling scores across months. No actual financial savings or prevented losses are measured. For clarity, AP values are on a 0--1 scale. Absolute differences subtract AP values; relative changes divide by the named comparator AP. Recall@1\% is the fraction of positives recovered among the highest-scored 1\% of records; recall and FPR at the frozen threshold use positive and negative denominators, respectively. In E11--E15 each path mean weights the four deployment blocks equally; each dataset/delay/policy grid mean weights 13 scenarios and three seeds equally (39 paths), not individual records. Update count excludes initialization; under the one-update cap its mean equals the fraction of paths that update. AP retention is 100 $\times$ mean AP of the evaluated policy / mean AP of the comparator. Update avoidance is 100 $\times$ (1 $-$ mean updates of the evaluated policy / mean updates of the comparator), defined for a positive comparator count. These ratios of grid means are not averages of pathwise ratios.

Computational metrics include subsequent fit count, wall-clock preprocessing plus training time, and cumulative training rows; initial fitting, inference, and monitoring are separately recorded. A descriptive criterion set for the original study is AP of at least 95\% of periodic AP with fewer fits and less fit time. It is not a formal noninferiority test. For the original AP10 versus periodic contrast, seed 42 is evaluated using 1,000 paired stratified bootstrap draws per month and delay (8,000 total), resampling positives and negatives separately with both policies evaluated on the same row indices. The percentile intervals condition on the cohort, prevalence and fitted models; they do not account for temporal dependence, training variability or multiple comparisons. Follow-ups report descriptive seed means and paired comparisons, not independent significance tests. The additional E15 sensitivity analysis pairs policies within scenario and seed, averages the three paired differences within each scenario, and resamples the 13 scenario means as blocks (20,000 draws with replacement; deterministic seed 20261211). We report a 2.5th--97.5th percentile resampling interval and leave-one-scenario-out means. These assess sensitivity to the composition of the designed grid, not uncertainty over independent temporal cohorts or a production outage population. No confirmatory p-value is calculated.

\section{Results}

\subsection{Original temporal and policy evaluation (RQ1--RQ3)}

The M3 validation AP averages 0.15406 and AUC 0.91222. Fraud prevalence rises from 0.922\% at M3 to 1.475\% at M7 (about 60\% relative increase). Static deployment AP averages 0.18203, while deployment AUC is 0.89632. AP therefore appears to increase relative to the validation reference, while ranking discrimination measured by AUC appears to decline. The benchmark does not isolate the cause of this divergence; prevalence, score distributions, and population composition can all contribute. The AP trajectory and floor are shown in Figure 2. Marginal PSI relative to the initial training cohort also increases: 24-hour velocity changes from 0.690 at M4 to 2.989 at M7, and credit risk score from 0.225 to 0.507. These are distribution diagnostics only; they do not identify a change in the conditional fraud mechanism. The complete five-feature, eight-month PSI matrix is included in the ancillary outputs.

\begin{figure}[htbp]
  \centering
  \includegraphics[width=0.92\linewidth]{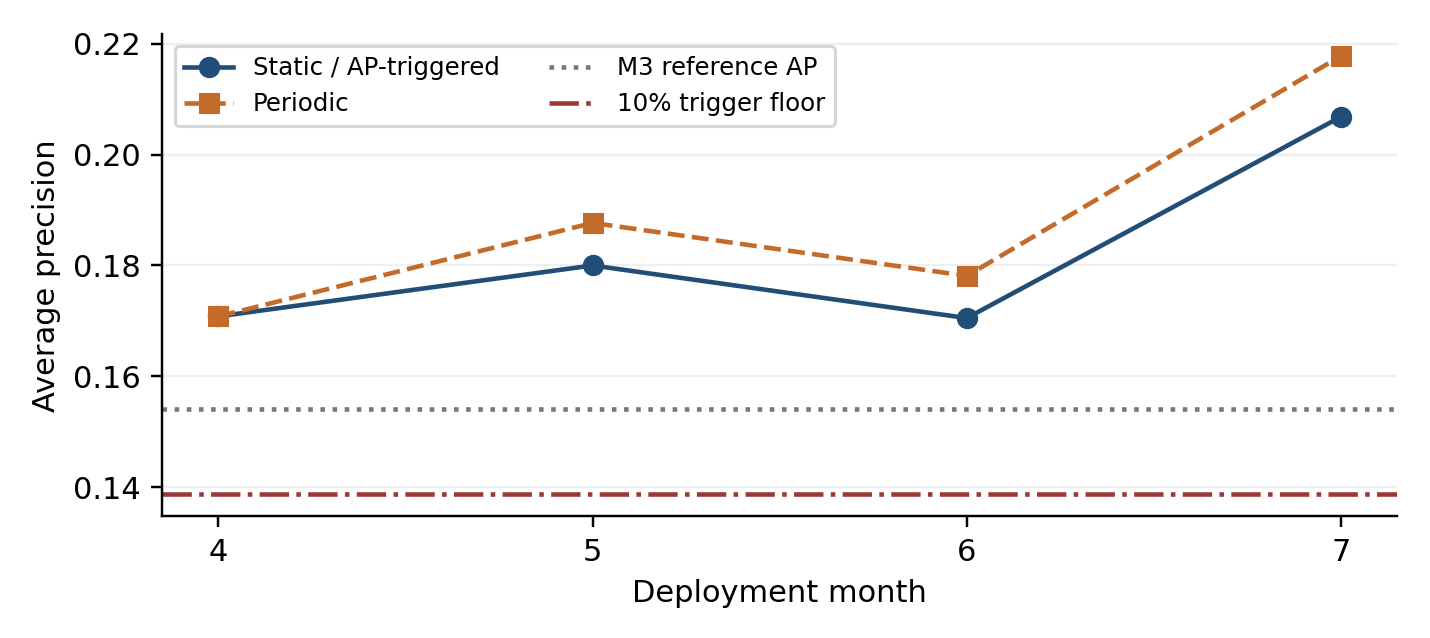}
  \caption{Original zero-additional-delay monthly AP, averaged across three seeds. The AP-triggered policies coincide with the static policy because the raw AP trigger requests no update in any BAF path in this experiment, so the trajectories are identical rather than merely similar. Reference and trigger lines represent seed-mean values for illustration; actual decisions use seed-specific floors.}
  \label{fig:fig2}
\end{figure}

\begin{table}[htbp]
  \centering
  \small
  \caption{Original M4--M7 mean monthly metrics (three-seed averages). Fit seconds exclude initialization. AP05 and AP15 coincide with AP10; the table reports AP10 only. Recall, FPR and recall@1\% are fractions. Periodic and rolling are unconstrained reference policies that may fit at each of the three post-initialization boundaries (cap 3), whereas the one-update policies spend at most one fit, so their AP differences combine signal and update-opportunity effects.}
  \begin{tabular}{rlrrrrrrr}
    \toprule
    \textbf{Delay} & \textbf{Policy} & \textbf{AP} & \textbf{AUC} & \textbf{Recall} & \textbf{FPR} & \textbf{R@1\%} & \textbf{Updates} & \textbf{Fit s} \\
    \midrule
    0 & Static & 0.18203 & 0.8963 & 0.491 & 0.039 & 0.215 & 0 & 0.00 \\
    0 & Periodic & 0.18859 & 0.8991 & 0.481 & 0.036 & 0.219 & 3 & 64.22 \\
    0 & Rolling & 0.18389 & 0.8967 & 0.484 & 0.037 & 0.214 & 3 & 30.99 \\
    0 & AP-triggered & 0.18203 & 0.8963 & 0.491 & 0.039 & 0.215 & 0 & 0.00 \\
    0 & Fixed M6 & 0.18610 & 0.8982 & 0.497 & 0.039 & 0.216 & 1 & 21.55 \\
    0 & Budget AP & 0.18203 & 0.8963 & 0.491 & 0.039 & 0.215 & 0 & 0.00 \\
    1 & Static & 0.18203 & 0.8963 & 0.491 & 0.039 & 0.215 & 0 & 0.00 \\
    1 & Periodic & 0.18755 & 0.8984 & 0.473 & 0.034 & 0.218 & 3 & 55.35 \\
    1 & Rolling & 0.18454 & 0.8964 & 0.459 & 0.033 & 0.216 & 3 & 33.83 \\
    1 & AP-triggered & 0.18203 & 0.8963 & 0.491 & 0.039 & 0.215 & 0 & 0.00 \\
    1 & Fixed M6 & 0.18498 & 0.8976 & 0.475 & 0.035 & 0.217 & 1 & 18.11 \\
    1 & Budget AP & 0.18203 & 0.8963 & 0.491 & 0.039 & 0.215 & 0 & 0.00 \\
    \bottomrule
  \end{tabular}
\end{table}

Periodic expansion appears to have the highest mean AP for both delay regimes (0.18859 and 0.18755); rolling updates attain 0.18389 and 0.18454. AP10, AP05, and AP15 never request a fit across all evaluated seeds and delays. Consequently their predictive metrics equal static. AP10 achieves 96.52\% and 97.06\% of periodic AP in the original study and meets the descriptive 95\% criterion, but static achieves the same quality with no monitoring-dependent update. No incremental benefit from adaptivity is established. At d=0, periodic uses 2,373,812 cumulative training rows and 64.22 seconds, versus 1,168,738 rows and 30.99 seconds for rolling. Under d=1 the corresponding figures are 2,018,630 rows and 55.35 seconds versus 1,229,091 rows and 33.83 seconds. These timings describe one execution environment, not a universal computational speedup.

At the frozen threshold, the static/AP policy has slightly higher recall than periodic at d=0 (0.4907 versus 0.4811) but also higher FPR (0.03884 versus 0.03586). Periodic has the higher precision (0.1555 versus 0.1443) and recall among the top 1\% (0.2190 versus 0.2149). Monitoring took about 0.084 s per replay and inference about 3.6--3.7 s for these policies, excluding initialization. Thus the relative ranking depends on the operational criterion and no blanket claim of better fraud detection follows from one metric.

\begin{table}[htbp]
  \centering
  \small
  \caption{Seed-42 paired bootstrap AP difference (AP10 minus periodic), original experiment, by delay and month. Each interval is a conditional percentile interval from 1,000 draws, not a cross-regime uncertainty estimate.}
  \begin{tabular}{rrrr}
    \toprule
    \textbf{Delay} & \textbf{Month} & \textbf{AP difference} & \textbf{95\% interval} \\
    \midrule
    0 & 4 & +0.00000 & [+0.00000, +0.00000] \\
    0 & 5 & -0.00865 & [-0.01529, -0.00117] \\
    0 & 6 & -0.00212 & [-0.01022, +0.00527] \\
    0 & 7 & -0.01120 & [-0.02009, -0.00323] \\
    1 & 4 & +0.00000 & [+0.00000, +0.00000] \\
    1 & 5 & -0.01103 & [-0.01854, -0.00383] \\
    1 & 6 & +0.00166 & [-0.00578, +0.00891] \\
    1 & 7 & -0.00551 & [-0.01285, +0.00250] \\
    \bottomrule
  \end{tabular}
\end{table}

M4 differences are zero because all policies share the initial model. Three intervals exclude zero in favor of periodic; the others overlap zero. These observations may be insufficient to establish equivalence, and the descriptive tolerance is not statistical noninferiority.

\subsection{One-update maintenance budget (RQ4)}

The M6 fixed schedule attains AP of 0.18610 (d=0) and 0.18498 (d=1), versus 0.18203 for the budget AP controller. The schedule consumes one update, while budget AP consumes none. Under d=0 the fixed update requires 21.55 s and under d=1 18.11 s. The difference in data maturity changes the training window: M0--M5 without extra delay, M0--M4 with extra delay. Budget AP avoids maintenance expense but does not improve on a static predictor. The equal-cap comparison may indicate a trade-off rather than establish a superiority claim.

\subsection{Stress test (E09; exploratory)}

Under 0\%, 10\%, 30\% and 50\% feature unavailability, the AP-based controller never updates, including its budgeted version. The largest eligible observed AP decline relative to the seed-specific M3 reference is approximately 1.97\%, well short of the 10\% trigger. This contrasts with the reduction in AP relative to clean deployment: static AP over M5--M7 decreases from 0.18577 to 0.16338 (12.05\%) at 50\% stress. In the same condition periodic AP is 0.17954 without additional delay and 0.17399 with delay. Under d=0 the static/AP deficit versus periodic is about 9.00\%, outside the original descriptive 5\% tolerance. Fixed-budget updating reaches 0.17448 and 0.16901, respectively. The input perturbation produces a loss relative to the clean counterfactual, yet the AP criterion is anchored to the older, lower M3 reference. This appears to be a blind spot of the particular rule, not proof that AP is generally unsuitable.

\subsection{Alternative feedback triggers (E10; exploratory, RQ5)}

\begin{table}[htbp]
  \centering
  \small
  \caption{E10 mean monthly AP (M5--M7) averaged over seeds. Static, AP10 and budget AP are identical; AUC and OR are identical in predictive metrics. The five common E09 policies reproduce the same monthly AP in E10. The "Budget AUC / OR" column reports the one-update AUC trigger; the OR policy produces identical predictive metrics because every OR trigger in this replay is attributed to the AUC condition, so a single value is shown.}
  \begin{tabular}{rrrrrr}
    \toprule
    \textbf{Delay} & \textbf{Stress (\%)} & \textbf{Static / AP} & \textbf{Periodic} & \textbf{Fixed M6} & \textbf{Budget AUC / OR} \\
    \midrule
    0 & 0 & 0.18577 & 0.19452 & 0.19120 & 0.19120 \\
    0 & 10 & 0.17977 & 0.18981 & 0.18543 & 0.18543 \\
    0 & 30 & 0.16982 & 0.18440 & 0.17958 & 0.17958 \\
    0 & 50 & 0.16338 & 0.17954 & 0.17448 & 0.17448 \\
    1 & 0 & 0.18577 & 0.19313 & 0.18970 & 0.18866 \\
    1 & 10 & 0.17977 & 0.18650 & 0.18378 & 0.18232 \\
    1 & 30 & 0.16982 & 0.17923 & 0.17505 & 0.17412 \\
    1 & 50 & 0.16338 & 0.17399 & 0.16901 & 0.16920 \\
    \bottomrule
  \end{tabular}
\end{table}

\begin{figure}[htbp]
  \centering
  \includegraphics[width=0.92\linewidth]{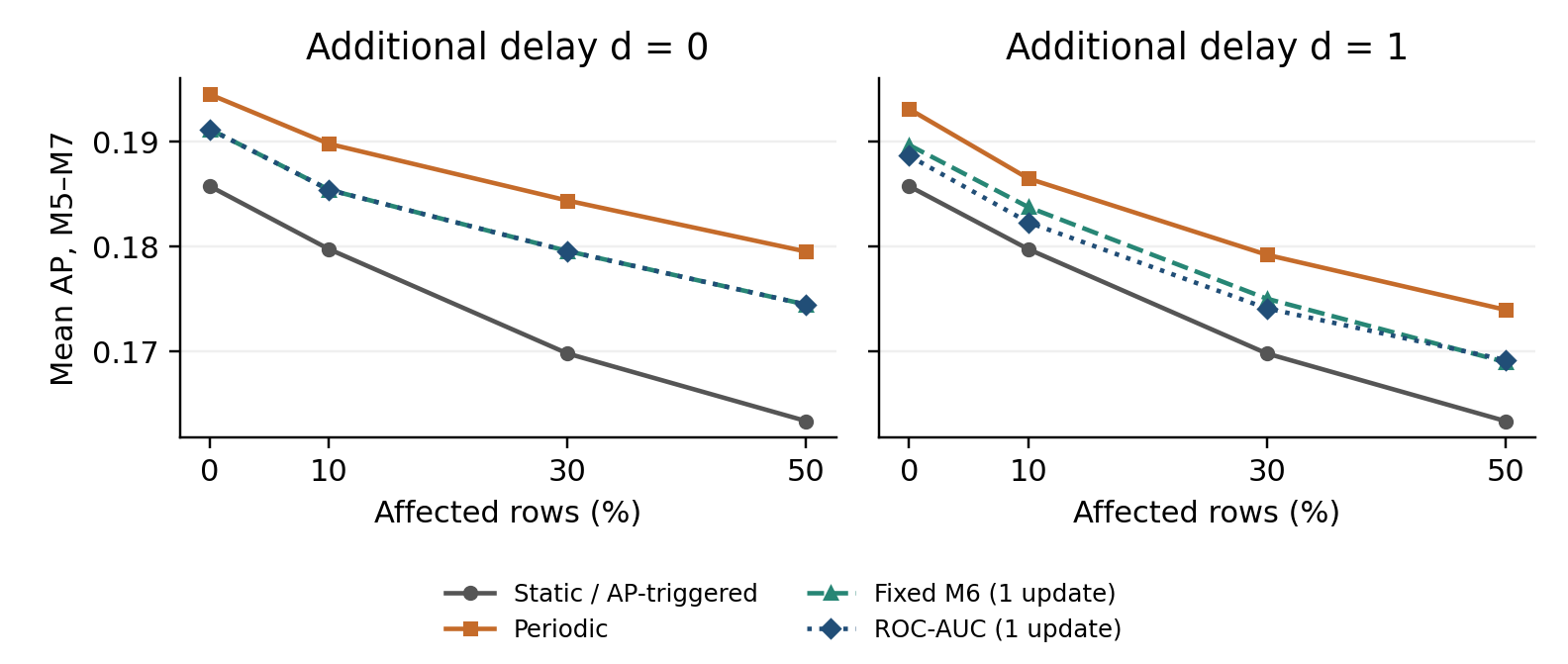}
  \caption{Stress severity versus mean AP over months 5--7. Under d=0 the ROC-AUC and fixed-M6 curves overlap; under d=1 the two schedules differ.}
  \label{fig:fig3}
\end{figure}

The AUC and OR policies consume exactly one update in each of 24 configurations per policy (4 severities $\times$ 2 delays $\times$ 3 seeds); AP10 and budget AP update in none. Both alternative controllers update in M6 when d=0 and M7 when d=1, always on M5 feedback. All OR triggers are attributed to AUC decline. Because d=0 AUC uses exactly the same update month and eligible history as the M6 schedule, their prediction-derived metrics are identical. Under d=1 the AUC policy updates one boundary later and can use M5 data, whereas the fixed schedule uses data through M4. The later schedule appears worse in mean AP at 0\%, 10\% and 30\% stress and slightly better at 50\% stress (0.16920 versus 0.16901, a difference of about 0.00020). This small difference does not establish a reliable adaptive advantage. AUC and OR also update in the clean condition, so their response is not specific to the simulated outage and could be replicated by a delay-aware predetermined schedule in this replay. This is a property of the fixed-threshold rule evaluated here, which has no sequential false-alarm control; sequential error-rate detectors such as DDM, the Page--Hinkley test and ADWIN offer an alternative monitoring design \cite{ref9}, and none was implemented as a comparator, so the result should not be read as evidence that ROC-AUC monitoring is inherently non-specific.

\begin{table}[htbp]
  \centering
  \small
  \caption{M3 development-only calibration for E10. AP floor is 90\% of M3 AP; AUC floor is the minimum of the fifth bootstrap percentile and M3 AUC minus 0.01. In each seed, the latter quantity determines the actual floor.}
  \begin{tabular}{rrrrr}
    \toprule
    \textbf{Seed} & \textbf{M3 AP} & \textbf{M3 AUC} & \textbf{AUC bootstrap p05} & \textbf{AUC floor} \\
    \midrule
    42 & 0.15418 & 0.91115 & 0.90507 & 0.90115 \\
    123 & 0.15415 & 0.91290 & 0.90729 & 0.90290 \\
    2026 & 0.15384 & 0.91259 & 0.90793 & 0.90259 \\
    \bottomrule
  \end{tabular}
\end{table}

\begin{figure}[htbp]
  \centering
  \includegraphics[width=0.92\linewidth]{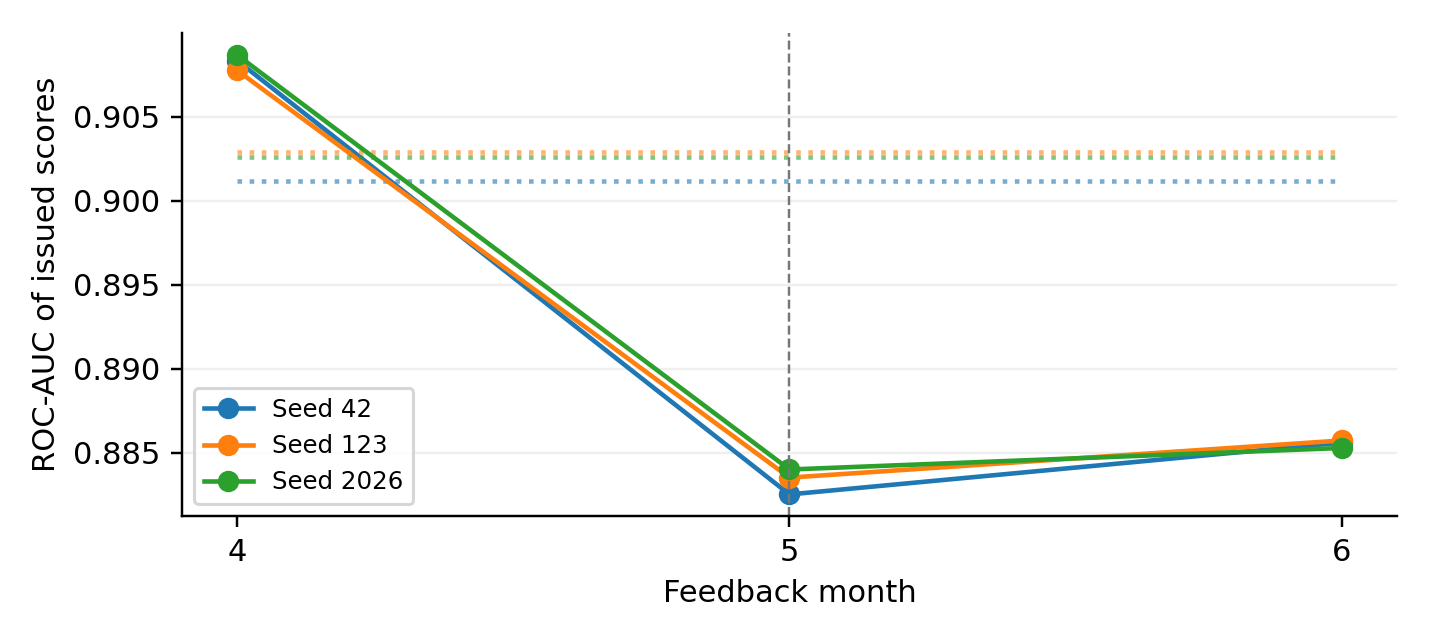}
  \caption{Example of monitored AUC with 50\% input stress and zero additional delay. The dotted horizontal lines indicate seed-specific floors; M5 feedback determines the single update at M6, whereas M6 feedback is observed only after the budget has been exhausted.}
  \label{fig:fig4}
\end{figure}

\begin{table}[htbp]
  \centering
  \small
  \caption{Severe stress (50\%) secondary metrics, M5--M7; fit time is summed across the full replay and averaged over seeds. Static also represents both AP-triggered policies; the budget AUC policy has the same predictive metrics as budget OR because all OR triggers are AUC-driven. Static, periodic, fixed, and AUC consume 0, 3, 1 and 1 fits, respectively.}
  \begin{tabular}{rlrrrrrr}
    \toprule
    \textbf{Delay} & \textbf{Policy} & \textbf{AP} & \textbf{AUC} & \textbf{Recall} & \textbf{FPR} & \textbf{R@1\%} & \textbf{Fit (s)} \\
    \midrule
    0 & Static & 0.16338 & 0.8818 & 0.389 & 0.027 & 0.196 & 0.00 \\
    0 & Periodic & 0.17954 & 0.8871 & 0.424 & 0.031 & 0.209 & 67.22 \\
    0 & Fixed M6 & 0.17448 & 0.8854 & 0.447 & 0.036 & 0.204 & 22.48 \\
    0 & Budget AUC & 0.17448 & 0.8854 & 0.447 & 0.036 & 0.204 & 23.05 \\
    1 & Static & 0.16338 & 0.8818 & 0.389 & 0.027 & 0.196 & 0.00 \\
    1 & Periodic & 0.17399 & 0.8850 & 0.391 & 0.027 & 0.205 & 57.62 \\
    1 & Fixed M6 & 0.16901 & 0.8840 & 0.368 & 0.023 & 0.200 & 18.61 \\
    1 & Budget AUC & 0.16920 & 0.8836 & 0.423 & 0.032 & 0.200 & 22.93 \\
    \bottomrule
  \end{tabular}
\end{table}

Under 50\% stress and d=0, budget AUC increases AP by 0.01110 absolute (6.79\% relative) over static/AP and retains 97.19\% of periodic AP using one rather than three updates. Its measured fit time is 23.05 s versus 67.22 s for periodic (65.71\% less), and it processes 794,989 versus 2,373,812 cumulative training rows. However, the fixed M6 policy attains identical AP with 22.48 s fit time, so the gain may be attributable to the update relative to no update, rather than to superior timing. Under d=1 budget AUC attains 0.16920 (97.25\% of periodic AP), and the fixed M6 policy attains 0.16901. The absolute AP benefit over static falls from about 0.01110 to 0.00582 under the additional delay. At the same frozen threshold, AUC achieves higher recall than periodic at 50\% stress in both regimes but also higher FPR. Recall@1\% is lower than periodic. These observations suggest the value of explicitly multi-metric evaluation rather than an unconditional performance claim.

\subsection{Variable timing, one-update regret and resource trade-off (E11; exploratory, RQ6)}

Table 8 summarizes the complete 13-scenario grid, using the common four-month AP objective. Fixed M5 appears to have the largest mean AP among the feasible constant schedules at both delays, with the smallest mean regret. Its advantage must be interpreted in light of the retrospective selection and equal scenario weighting. The AUC trigger updates in every E11 path, including clean cases. AP remains inactive. The availability-aware rule updates in 18/39 paths without additional delay and 12/39 with one extra month of delay: all six persistent scenarios at d=0 and four of six at d=1, across the three seeds. It never updates on clean or single-month outages. For persistent onset M6 under d=1, the first affected labels would mature after M7, outside the evaluation horizon. This pattern suggests selectivity under the designed scenarios, rather than a general guarantee of useful updates.

\begin{table}[htbp]
  \centering
  \small
  \caption{E11 mean AP, hindsight regret and update count per path. D0 and D1 denote no and one additional month of label delay. All averages equally weight 13 scenarios and three seeds. Static and both AP-triggered policies share one row because neither AP rule updates in this grid, so they occupy a single point in the AP/update plane.}
  \begin{tabular}{lrrrrrr}
    \toprule
    \textbf{Policy} & \textbf{AP D0} & \textbf{AP D1} & \textbf{Regret D0} & \textbf{Regret D1} & \textbf{Updates D0} & \textbf{Updates D1} \\
    \midrule
    Static / AP & 0.17317 & 0.17317 & 0.007018 & 0.005598 & 0.000 & 0.000 \\
    Fixed M5 & 0.17989 & 0.17834 & 0.000297 & 0.000426 & 1.000 & 1.000 \\
    Fixed M6 & 0.17916 & 0.17725 & 0.001031 & 0.001521 & 1.000 & 1.000 \\
    Fixed M7 & 0.17675 & 0.17614 & 0.003439 & 0.002627 & 1.000 & 1.000 \\
    AUC trigger & 0.17969 & 0.17666 & 0.000501 & 0.002109 & 1.000 & 1.000 \\
    Availability & 0.17697 & 0.17489 & 0.003219 & 0.003877 & 0.462 & 0.308 \\
    \bottomrule
  \end{tabular}
\end{table}

Mean hindsight oracle AP is 0.18019 (D0) and 0.17877 (D1). The availability-aware policy (Availability in Table 8) has AP of 0.17697 and 0.17489 versus 0.17989 and 0.17834 for fixed M5; the relative AP retained is 98.38\% and 98.06\%, respectively. Its mean fit count falls by 53.85\% and 69.23\%. Mean cached fit time is the total cached fitting time accumulated along a replay path, averaged over paths, rather than the duration of an individual fit, so a policy that fits later can accrue more seconds with fewer fits. It falls from 19.19 to 10.71 s and from 15.45 to 6.48 s (44.19\% and 58.08\%). These timing savings exclude initial training, inference and monitoring. On persistent scenarios alone without additional delay, the availability-aware rule has AP 0.17589 versus 0.17600 for fixed M5, both with one update. On clean and transient scenarios the rule retains the initial model, forgoing possible gains from fitting on the newly eligible clean or partly affected history. Thus, outage selectivity may not be equivalent to predictive superiority.

\begin{figure}[htbp]
  \centering
  \includegraphics[width=0.92\linewidth]{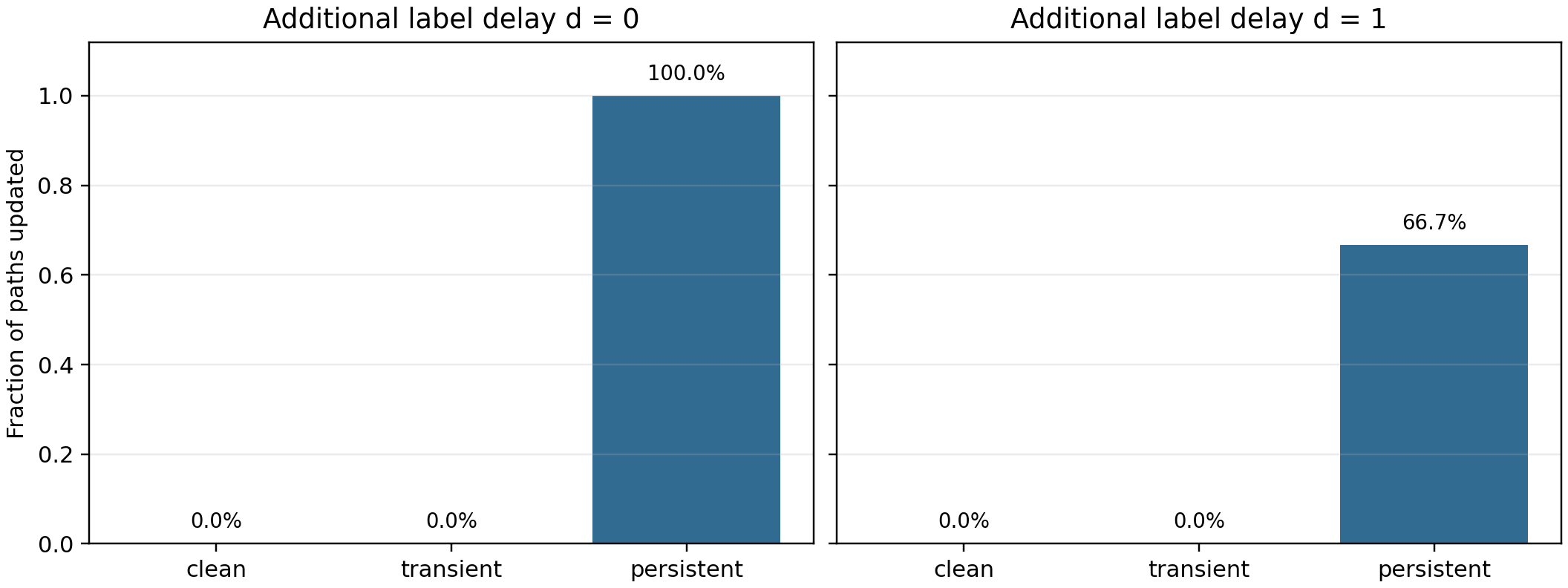}
  \caption{E11 scenario-stratified fraction of paths with an availability-aware update. Each persistent scenario has three seeds per delay.}
  \label{fig:fig5}
\end{figure}

\begin{figure}[htbp]
  \centering
  \includegraphics[width=0.92\linewidth]{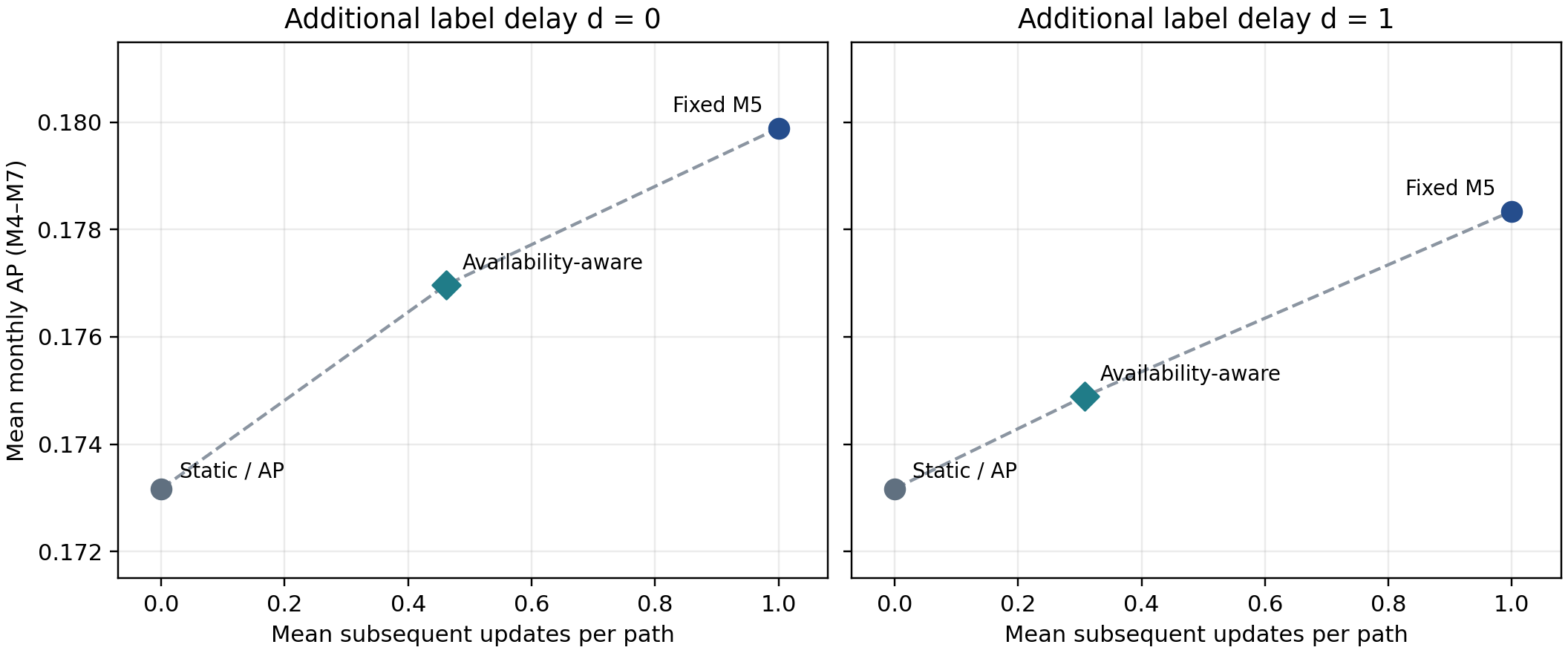}
  \caption{E11 nondominated policies under the mean AP and update-count objectives. Each point is the mean over the same 39 scenario/seed combinations at the indicated delay. Static and AP appear to overlap; other always-update policies appear to have lower mean AP than fixed M5 (Table 8).}
  \label{fig:fig6}
\end{figure}

\subsubsection{Cost-sensitive decision comparison}

A policy with lower predictive utility can still be useful if its saved updates have sufficient value. To make the trade-off explicit, define the descriptive utility ${V}_{\lambda }(\pi )=\hat{J}(\pi )-\lambda \hat{N}(\pi )$, where $\hat{J}$ and $\hat{N}$ are grid-averaged average precision (AP) and subsequent update count, and $\lambda \ge 0$ denotes the AP-equivalent cost of one fit. This is a sensitivity calculation using existing results, not a fitted reward function or monetary estimate. Fixed M5 appears to dominate the other always-update policies in mean AP at identical update counts. The static policy and both AP-triggered policies never update, so they occupy a single point, labelled Static / AP in Table 8 and Figure 6; that point, the availability-aware policy and fixed M5 form the three nondominated mean points in the two-dimensional AP/update-count comparison. The crossover between availability-aware and fixed M5 occurs at $({\hat{J}}_{M5}-{\hat{J}}_{A})/(1-{\hat{N}}_{A})$; the crossover with static occurs at $({\hat{J}}_{A}-{\hat{J}}_{static})/{\hat{N}}_{A}$.

\begin{table}[htbp]
  \centering
  \small
  \caption{AP-equivalent cost per fit at the two utility crossovers, derived from the archived E11 averages.}
  \begin{tabular}{rrr}
    \toprule
    \textbf{Additional delay} & \textbf{Fixed M5 / availability-aware} & \textbf{Availability-aware / static} \\
    \midrule
    0 & 0.005427 & 0.008231 \\
    1 & 0.004986 & 0.005592 \\
    \bottomrule
  \end{tabular}
\end{table}

For costs below the first crossover, fixed M5 has the largest grid-average scalarized utility. Between the crossovers, the availability-aware policy has the largest utility among evaluated policies. Beyond the second, static/AP is preferred (ties at the boundaries). The interval narrows with additional label delay. These are conditional break-even values for the chosen scenario weights, mean AP objective and per-fit cost assumption; they are not estimated economic values and were not used to tune or select policies prospectively. A different mixture of clean, transient and persistent conditions may alter the frontier.

\subsection{Prevalence masking (E12; exploratory, RQ7)}

For the clean static BAF replay, M3 AP is 0.15406; M7 raw AP is 0.20682, but M7 standardized AP is 0.14846 and ROC-AUC is 0.89328 (M3: 0.91222). Holding prevalence at the M3 value in the weighted calculation reverses the apparent improvement at M7. In the 24 primary paths, raw AP triggers zero times, standardized AP triggers in 17 paths, and ROC-AUC triggers in all 24. Across 60 eligible feedback events (4 severities $\times$ 3 seeds $\times$ (3 + 2 eligible boundaries)), 22 (36.67\%) satisfy the masked-flag definition. First-trigger rates are 0/24, 17/24 (70.83\%) and 24/24 (100\%), respectively; the event count can include multiple observations from a single path. These are descriptive, overlapping events, not independent samples or detection sensitivity relative to a known degradation ground truth. The M7 raw-minus-standardized contrast (0.05836 AP) quantifies reweighting at the M7 score distributions, whereas M7 standardized minus M3 AP is $-$0.00560. These are reference-dependent descriptive contrasts, not independent causal effects. A masked flag is a threshold disagreement, not a confirmed outage or a missed beneficial update.

\begin{figure}[htbp]
  \centering
  \includegraphics[width=0.92\linewidth]{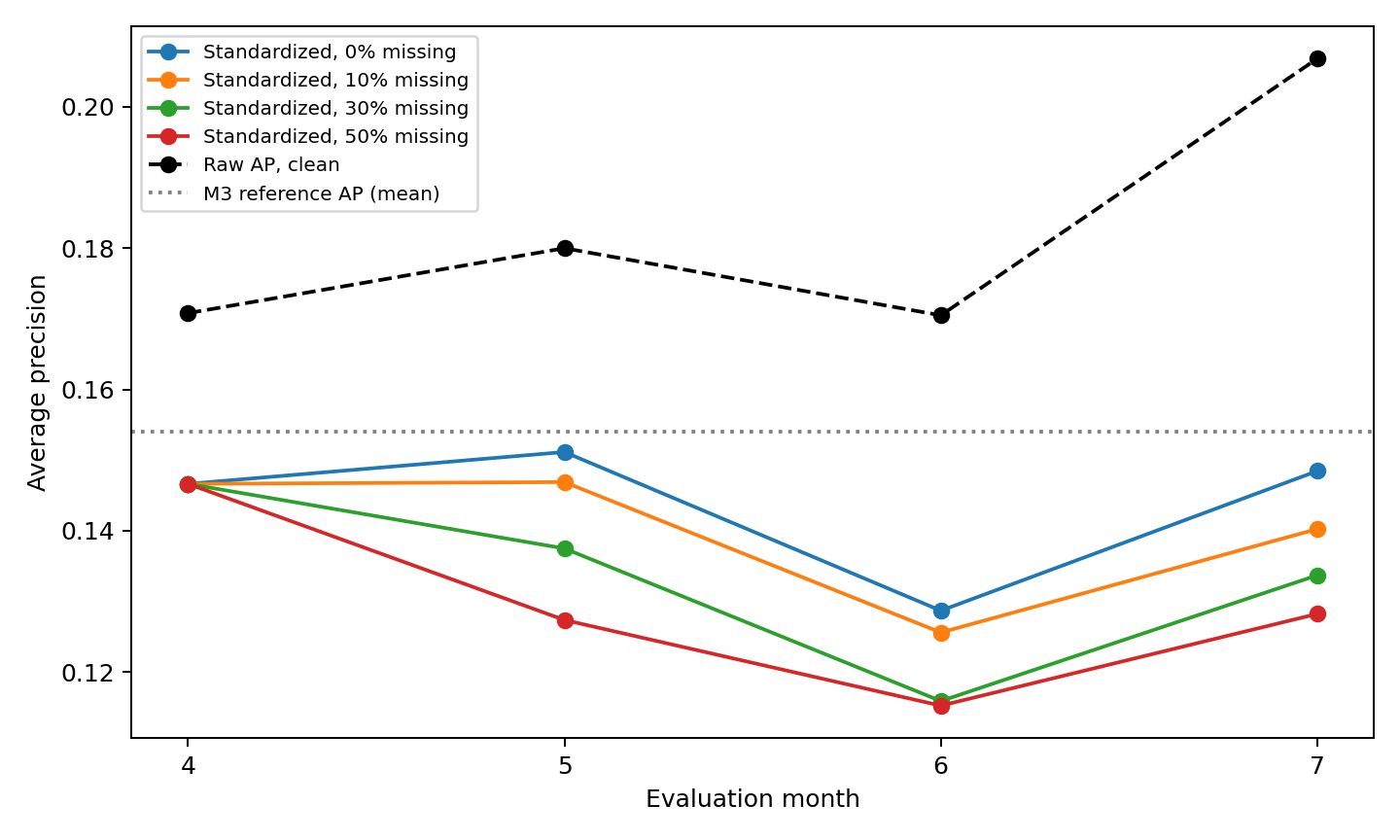}
  \caption{Static BAF raw AP in the clean control and standardized AP across stress severities (E12).}
  \label{fig:fig7}
\end{figure}

\subsection{Controller ablation and independent benchmark (E13--E14; RQ8--RQ9)}

\begin{table}[htbp]
  \centering
  \small
  \caption{Mean AP / mean subsequent updates per path (E13--E14). Each cell averages 39 paths (13 scenarios $\times$ 3 seeds); AP averages blocks 4--7. With a one-update cap, mean updates equals the update fraction. The second value in each cell is the mean number of subsequent fits per path over those same 39 paths, so 0.462 denotes 18 of 39 paths updating. M5--M7 denote block indices on FDH.}
  \begin{tabular}{lrrrr}
    \toprule
    \textbf{Policy} & \textbf{BAF d=0} & \textbf{BAF d=1} & \textbf{FDH d=0} & \textbf{FDH d=1} \\
    \midrule
    Static & 0.17317 / 0.000 & 0.17317 / 0.000 & 0.22214 / 0.000 & 0.22214 / 0.000 \\
    Fixed M5 & 0.17989 / 1.000 & 0.17834 / 1.000 & 0.23583 / 1.000 & 0.23381 / 1.000 \\
    Fixed M6 & 0.17916 / 1.000 & 0.17725 / 1.000 & 0.22945 / 1.000 & 0.22834 / 1.000 \\
    Fixed M7 & 0.17675 / 1.000 & 0.17614 / 1.000 & 0.22556 / 1.000 & 0.22480 / 1.000 \\
    Raw AP trigger & 0.17317 / 0.000 & 0.17317 / 0.000 & 0.22975 / 0.923 & 0.22506 / 0.615 \\
    ROC-AUC trigger & 0.17969 / 1.000 & 0.17666 / 1.000 & 0.22975 / 0.923 & 0.22506 / 0.615 \\
    Availability-ready & 0.17697 / 0.462 & 0.17489 / 0.308 & 0.22526 / 0.462 & 0.22340 / 0.308 \\
    Standardized AP & 0.17902 / 1.000 & 0.17564 / 0.564 & 0.22975 / 0.923 & 0.22506 / 0.615 \\
    Raw AP + gate & 0.17317 / 0.000 & 0.17317 / 0.000 & 0.22526 / 0.462 & 0.22340 / 0.308 \\
    ROC-AUC + gate & 0.17825 / 0.846 & 0.17559 / 0.692 & 0.22526 / 0.462 & 0.22340 / 0.308 \\
    PAAR & 0.17798 / 0.846 & 0.17482 / 0.282 & 0.22526 / 0.462 & 0.22340 / 0.308 \\
    \bottomrule
  \end{tabular}
\end{table}

On BAF, the standardized-AP trigger yields higher downstream mean AP than the raw-AP trigger (0.17902 versus 0.17317 at zero additional delay, 0.17564 versus 0.17317 at one additional month); the difference reflects the updates that standardization causes the policy to request, not a change in the classifier's predictions or in the AP metric itself. With the compatibility gate, PAAR chooses 33/39 and 11/39 updates at the two delays; it retains 98.94\% and 98.03\% of fixed M5 AP while avoiding 15.38\% and 71.79\% of updates. However, at zero additional delay its measured mean fit time is 21.37 s versus 19.19 s for fixed M5 despite fewer updates; later fits can be larger. The AUC-compatible rule achieves higher AP with the same mean update count at zero delay. At the longer delay availability-only AP is slightly higher than PAAR. These results may therefore constitute important negative findings, rather than evidence of superior adaptive timing.

On FDH, the validation prevalence is 0.878\% and deployment prevalence remains near 0.884--0.905\%. Raw AP, standardized AP and AUC triggers select identical schedules in this replay. PAAR, both compatibility ablations and availability-ready select the same update month (or no update), with identical update counts and mean AP, on all 39/39 matched paths at each delay (78/78 total for each comparison). This is decision-level agreement on the tested grid, not algebraic equivalence of their rules. PAAR uses 18/39 and 12/39 updates; mean AP is 0.22526 and 0.22340 compared with 0.23583 and 0.23381 for fixed block 5. It retains 95.52\% and 95.55\% of the fixed schedule's AP, at 53.85\% and 69.23\% fewer updates. Fixed block 5 is the retrospective AP oracle for every FDH path. The limited added value of standardization under relatively stable prevalence is consistent with the mechanism being context-dependent, but does not demonstrate causality across datasets; feature sets and fraud generation also differ.

\begin{figure}[htbp]
  \centering
  \includegraphics[width=0.92\linewidth]{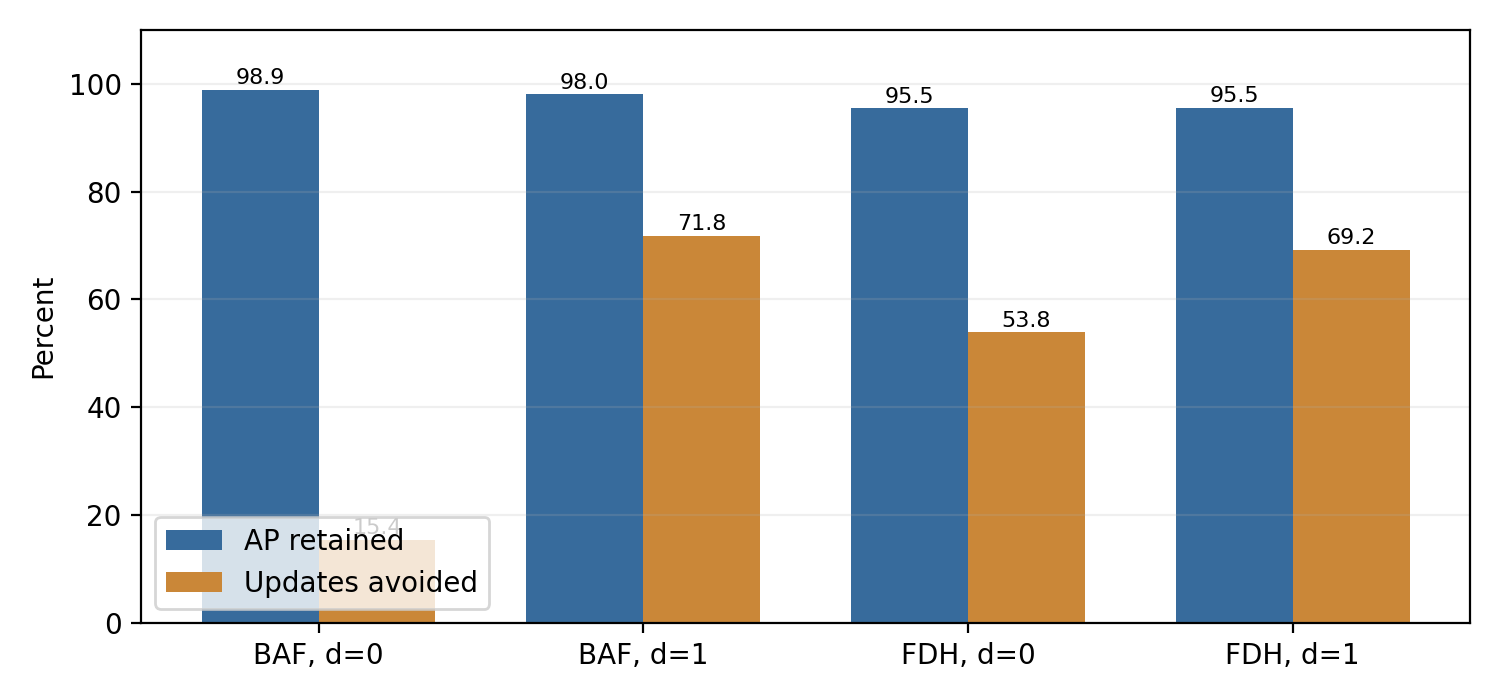}
  \caption{Cross-benchmark AP retention and update savings of PAAR relative to fixed block 5.}
  \label{fig:fig8}
\end{figure}

\subsection{Exploratory cost proxy comparison (E15)}

\begin{table}[htbp]
  \centering
  \small
  \caption{Mean hypothetical utility at $\lambda =0.005$; full grid is archived. Entries are mean AP minus 0.005 times the mean number of subsequent fits (AP-equivalent utility, not raw AP). Each cell averages 39 matched paths; seven of the 15 evaluated policies are shown. The full policy/cost grid is archived.}
  \begin{tabular}{lrrrr}
    \toprule
    \textbf{Policy} & \textbf{BAF d=0} & \textbf{BAF d=1} & \textbf{FDH d=0} & \textbf{FDH d=1} \\
    \midrule
    Static & 0.173170 & 0.173170 & 0.222140 & 0.222140 \\
    Fixed M5 & 0.174892 & 0.173343 & 0.230833 & 0.228813 \\
    PAAR & 0.173746 & 0.173413 & 0.222950 & 0.221860 \\
    Raw AP instant & 0.173170 & 0.173170 & 0.225133 & 0.221984 \\
    Raw AP cumulative & 0.173170 & 0.173170 & 0.225133 & 0.221984 \\
    sAP instant & 0.173588 & 0.173030 & 0.225133 & 0.221984 \\
    sAP cumulative & 0.174026 & 0.172735 & 0.225133 & 0.221984 \\
    \bottomrule
  \end{tabular}
\end{table}

At the illustrative cost of 0.005, PAAR ranks first by mean utility for BAF with one additional delay (0.173413 versus 0.173343 for fixed M5). The difference of approximately 0.000070 is in hypothetical utility, not predictive AP. PAAR has lower raw AP and saves updates; the utility ranking depends on their chosen exchange rate. PAAR does not appear to rank first for BAF without additional delay or either FDH setting. The standardized cumulative proxy has higher utility than PAAR on BAF without additional delay (0.174026 versus 0.173746); on FDH, raw and standardized cumulative proxies select the same schedules. Across the 20 dataset/delay/cost combinations, PAAR ranks first only once. Across the grid used here ($\lambda$ from 0.0025 to 0.04), static (no update) is a utility maximizer at the highest cost and fixed M5 at the lowest for all four dataset/delay combinations. The availability-aware crossover intervals in Table 9 apply to the earlier E11 BAF comparison, not the expanded E15 policy set. These are post-hoc grid rankings, not evidence of superiority over a published algorithm.

Paired sensitivity of the narrow E15 contrast. At BAF d=1 and cost 0.005, the archived E13 path-level PAAR-minus-fixed-M5 mean AP difference is $-$0.00351918, with 28/39 fewer updates (mean savings 0.717949). The mean utility difference is +0.00007056 using unrounded values. PAAR has higher utility on 21/39 matched paths and lower utility on 18/39 (ties defined within 10$^{-12}$); 7/13 scenario means are positive. The descriptive scenario-resampling percentile interval is [$-$0.000451, +0.000625]; leave-one-scenario-out mean differences range from $-$0.000085 to +0.000191. Thus even the sign changes with scenario composition. The near-tie therefore may not constitute a robust advantage. At BAF d=0, the corresponding paired mean utility difference is $-$0.001146, with a scenario-resampling interval [$-$0.001820, $-$0.000449]. The analysis uses the archived E13 \texttt{policy\_summary.csv} and the utility definition from E15; its public script is \texttt{validation/paired\_e15\_sensitivity.py}. No model refitting, new temporal observations or independent confirmation is involved.

\begin{figure}[htbp]
  \centering
  \includegraphics[width=0.92\linewidth]{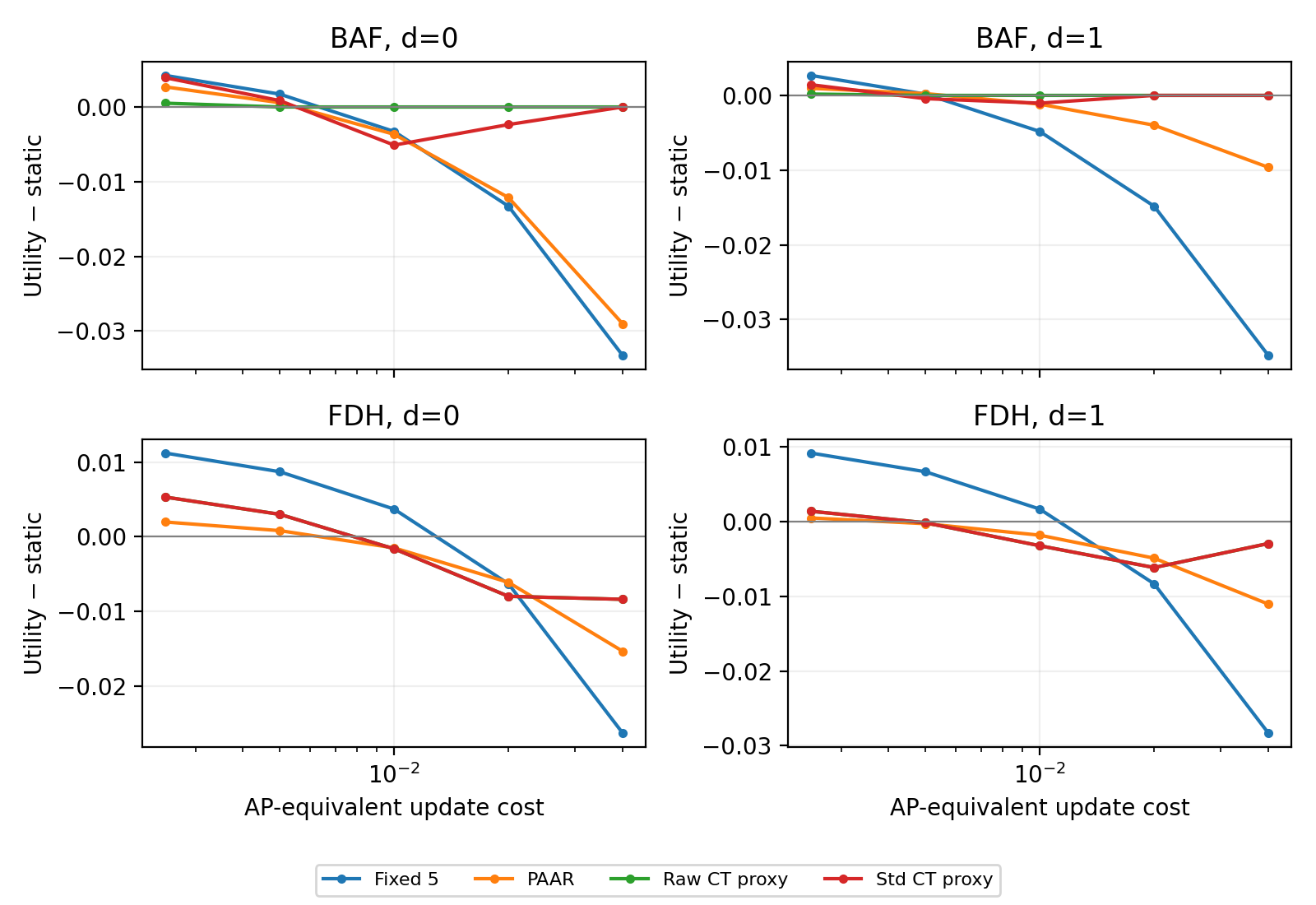}
  \caption{Cost-sensitive utility relative to static for selected policies (E15).}
  \label{fig:fig9}
\end{figure}

\subsection{Integrity checks}

The four archives contain 192, 480, 672 and 2,184 monthly metric rows, respectively, for a total of 3,528 records across 882 policy evaluation paths. Separate executable comma-separated values (CSV) audits indicated unique stage-specific keys, matching decision records, eligible recorded training histories and finite budgets. The shared 480 E09/E10 records and 120 original/E10 clean-control records match on all six predictive metrics. The manifests report a common dataset digest and the E09/E10 mask audits match. The E11 audit reconstructs all 234 adaptive schedule choices from archived static metrics and observed missingness, checks mask counts and Secure Hash Algorithm 256-bit (SHA-256) digests, verifies selected-path metrics against fixed schedules, and recomputes means, fit counts, fit costs, oracle average precision (AP) and regret. The hosted GitHub Actions archive-validation run (48637821953) completed successfully. These checks establish internal consistency of the recorded archives, not independent replication of model training.

Full E10 score-level verification independently recomputed average precision, receiver operating characteristic area under the curve (ROC-AUC), precision, recall, false positive rate and recall at the top 1\% from the exported scores, ground-truth labels and application identifiers. Four disjoint batches covered the complete manifest grid: 168 prediction files, 672 monthly records and 4,032 metric comparisons. Every comparison passed at absolute tolerance ${10}^{-10}$; the maximum absolute discrepancy was $1.3878\times {10}^{-16}$. The machine-readable report records the file digests, software versions, coverage and error bounds (status \texttt{PASS\_FULL}). This is independent score-to-metric verification, not independent fitting, authentication of the original dataset or validation of upstream feature provenance. E11 raw prediction arrays were not supplied and E11 therefore has archive-level verification only. E12 additionally checks all 168 hashes and reproduces 1,344 raw AP/AUC comparisons. E13 regenerates three initial models; its reported checks are not independent post-update fitting. A separate archive audit reconstructs 1,638 decision entries in each of E13 and E14, verifies mean AP and aggregate values, checks E12 feedback counts and hashes, and reruns E15 from the archived inputs. E14 raw scores are not available for an independent prediction-level audit. E01--E11 contain 3,528 metric rows and E13--E14 contribute 6,864 further rows, some reused in E13; E12 re-analyzes E10 rather than generating independent predictions, and E15 reuses E13--E14 outcomes. No combined sample-size or statistical-independence claim is made.

\section{Discussion}

\subsection{What the results establish}

The original AP-based heuristic appears to avoid retraining but remains indistinguishable from the static baseline. The stress experiment suggests that a reference-based trigger can fail to activate even when a controlled perturbation measurably degrades scores relative to clean deployment. The prevalence increase and AUC decline relative to M3 underscore the possibility that AP should not be interpreted as a pure discrimination measure. E12 evaluates the fixed-prevalence score reweighting implied by Eq. (4); it provides evidence consistent with prevalence masking in the observed score distributions without establishing prevalence as the sole cause of trigger failure. E14 suggests that standardized AP need not improve decisions when prevalence is comparatively stable.

The exploratory AUC floor appears more responsive in this particular cohort sequence. It uses one update in all tested configurations and appears to deliver more AP than not updating. The evidence nevertheless does not distinguish useful feedback-driven timing from a schedule that happens to choose the same boundary. The OR controller appears to supply no measurable added predictive benefit because the AUC condition dominates. Periodic retraining appears to remain the highest-AP policy in the E01--E10 aggregate comparisons where it is evaluated. A one-update schedule may offer a useful reference for the cost--quality compromise; a more complex controller would require evidence of added value against that reference, not simply a reduction in fit count relative to an unconstrained baseline.

\subsection{Implications for resource-bounded AI}

A practical model-maintenance controller must distinguish two questions: whether current predictions show evidence of degradation, and whether spending the next unit of computation will improve future decisions enough to justify its cost. A threshold answers only the first, imperfectly. In this study the AP threshold is too insensitive relative to an early reference; the AUC threshold is active even without imposed stress. With delayed labels, a decision cannot respond immediately to current data deterioration. The one-update allowance also makes premature updates consequential because later evidence cannot trigger another fit. E11 suggests that a direct availability signal and readiness gate can distinguish the simulated persistent and transient conditions, yet a fixed early update achieves higher AP and smaller predictive regret. That ordering holds for this one-update, monthly-decision replay with delayed label eligibility; adaptive policies built to guarantee strict resource budgets provide a different comparison point \cite{ref34}, and the experiment does not establish that fixed schedules are generally preferable. The cost analysis quantifies conditions under which conserving an update can outweigh the observed AP loss. This does not establish that missingness is an adequate proxy for true model-update benefit. E13 and E14 further suggest that a same-regime gate may trade away AP for update conservation, and that a fixed schedule can be preferable even on the separate benchmark. E15 compares simple cost-threshold proxies under the same budget; the full published cost-aware optimizers, longer horizons, actual utility models and independently chosen outage distributions remain future work.

\subsection{Operational and ethical considerations}

Both benchmarks are synthetic \cite{ref19,ref32}, and we evaluate scores rather than automatic application rejection. In actual high-stakes financial decisions, false positives may cause legitimate customers to be rejected or investigated \cite{ref35,ref36}. Threshold policy, human oversight, feature timing, subgroup performance and compliance constraints require separate validation. BAF includes demographic-related variables and was developed in part to support fairness evaluations \cite{ref19,ref37}; this study uses the Base variant and does not measure group fairness. The proposed controllers should not be taken as evidence of fair, lawful or effective production deployment. No internal company data or operational fraud-prevention outcomes are used.

\section{Limitations and threats to validity}

\textbf{Internal validity.} Chronological gating, frozen predictions and explicit label eligibility reduce temporal leakage in the replay. However, the experiment assumes that retained engineered features are available at scoring and does not audit upstream feature generation. Because the benchmark is synthetic, even a perfect split may not establish whether its generating process preserves all temporal dependencies. The assumption that all outcomes eventually become known may not reflect selective investigation or policy-dependent label acquisition. The corruption is uniform row selection with simultaneous missingness in five features, and retraining sees corrupted rows once labels mature; other outage mechanisms or recovery patterns may behave differently.

\textbf{Construct validity.} ROC-AUC and AP summarize ranking rather than actual monetary prevention or probability calibration. Increased fraud prevalence can affect AP \cite{ref16}, and a whole-curve ROC-AUC averages over decision thresholds including ones that are not operationally realistic \cite{ref38}, so it need not reflect performance at a single operating point. The bootstrap calibration is heuristic and may not control repeated-testing false alarms; the clean-condition firing of the AUC trigger therefore characterises this fixed-threshold design, for which no sequentially calibrated comparator was implemented, and does not establish that AUC-based monitoring is inherently non-specific. The resource constraint counts updates rather than elapsed compute, money, or analyst effort. Timing includes preprocessing and fitting but excludes initial training, inference and monitoring, so savings do not represent total system cost. Timing may vary with CPU allocation and runtime load. The simulated stress is not genuine adversarial or conditional concept drift, and no event-level detection latency is measured.

\textbf{External and statistical validity.} Two synthetic benchmarks, one model family, and four deployment blocks per benchmark are evaluated; E09/E10 stress spans three BAF months, and E11 includes onsets as early as M4. Three model seeds do not provide independent temporal replications. E09--E13 follow observed preceding results and reuse the same BAF evaluation months; E15 is post-hoc across both benchmarks; the scenario stress mechanisms also overlap. The findings are exploratory and subject to selection effects. The conditional bootstrap intervals do not account for future regimes, multiple comparisons or fitting uncertainty. Neither the 5\% descriptive tolerance nor a small AP difference demonstrates statistical equivalence. Only the seed-42 AP10-versus-periodic contrast in Table 4 has an interval; every other headline comparison---the E09/E10 policy means, the E11 schedule contrasts, the E13/E14 retention and update-savings figures, the Table 9 crossovers and the E15 utility differences apart from the paired sensitivity reported in the text---is a descriptive mean over three seeds, and the orderings among them are correspondingly descriptive rather than established. Although E11 exhausts the four feasible one-update schedules within this short horizon, the hindsight best constant schedule is not independently selected. The cost frontier depends on synthetic scenario weights and a hypothetical AP-equivalent per-fit cost. Batch availability is visible before scoring and its threshold was not externally calibrated. External validation on longer and independently collected cohorts is required before claiming general benefits of adaptive timing. The comparison also concerns batch full retraining, in which each update is a discrete refit on recent batches rather than continuous incremental training \cite{ref7}; incrementally updated deployments are not represented, and the policy ordering reported here should not be assumed to transfer to them. The paired scenario resampling and leave-one-scenario-out sensitivity may address variation within the designed grid, but cannot, by themselves, correct adaptive experiment selection or dependence across shared benchmark months. The E15 cost choice and favorable setting were identified retrospectively; the interval is descriptive and does not justify a significance claim.

The full alternative retraining methods described in \cite{ref20,ref21,ref22,ref23} were not implemented as experimental baselines. E15 implements only adapted instantaneous and cumulative AP-deficit thresholds inspired by \cite{ref20}; it omits query-level similarity and offline tuning. Consequently, the results do not establish relative performance against the published algorithms. The observed AP gains from prevalence adjustment do not establish that PAAR is a novel general optimizer. E14 transfers frozen logic, not a learned utility model; both datasets are synthetic, and the short horizon and modeled complete label acquisition limit generalization. A full published-policy baseline remains a substantive experimental limitation, not a resolved comparison. In particular, the AP-deficit proxies must not be interpreted as CARA implementations. Future comparisons should freeze the adaptation of each method and calibrate its parameters on development data only, use the same delayed-feedback information and one-fit cap, and report both raw AP and cost-adjusted utility on independent evaluation cohorts.

\section{Conclusion}

This work appears to distinguish monitoring quality from the value of a resource-bounded retraining action. On BAF, prevalence-standardized AP exposes degradation masked by raw AP; an availability-aware gate can conserve the single update at a predictive cost. PAAR appears to improve on the inactive BAF raw-AP controller, although fixed M5 exhibits greater mean AP and the ROC-AUC-compatible ablation can be better at equal mean updates. On the independent synthetic FDH benchmark, PAAR appears to select the same update schedules as availability-ready on the evaluated paths, suggesting that standardized AP may add no decision-level benefit. The exploratory cost-grid comparisons suggest that, across the 20 dataset/delay/cost settings examined, simple fixed or static strategies often maximize the chosen utility; the sole PAAR first-place setting is a near-tie whose sign is sensitive to scenario weighting. The scientific contribution may be understood as an empirical characterization of these interactions and failure modes under delayed labels and feature outages, rather than a claim of universal algorithmic superiority. All of the above holds for a one-update allowance, monthly decision cells and the two modelled label delays; it does not establish that fixed or periodic schedules outperform trigger-based policies in other maintenance regimes. Further work may require longer independent real-world cohorts, actual confirmation times and costs, and faithful evaluation of published cost-aware methods.

\section{Data, code and reproducibility}

The public BAF Base CSV is available from Kaggle; the authors' documentation and original experiments are available at Feedzai's BAF repository. Although the dataset is not redistributed, the public reproducibility repository contains the original and follow-up notebook and Python implementations, environment information, result CSVs, manifests, tests, and audit scripts. FDH data are obtained from the pinned official repository \cite{ref32}; the raw transactions are not redistributed. Input requirements differ by stage: E01--E11 use the BAF Base CSV; E12 additionally uses the archived or regenerated E10 prediction arrays and associated verification inputs, and E13 reuses the E11 fixed-schedule outcomes after regenerating the initial models. E14 uses the 183 daily FDH files from the pinned source repository, grouped into eight chronological blocks. E15 requires no raw data or model fitting, only the archived E13 and E14 inputs (including path summaries and monitoring metrics). E12--E14 notebooks support Colab and E15 uses only archived CSVs. The extended audit is \texttt{validation/audit\_e12\_e15.py}. The notebooks can be executed on CPU with the same Base CSV and seed settings. The original experiment code, aggregate and detailed CSVs, manifests, and validation utilities are available in the public research repository; raw dataset rows and prediction arrays are not redistributed. The GitHub repository (\url{https://github.com/Balaji-kk/Adaptive-AI-Fraud-Research}) is publicly accessible; original research software is available under the MIT license. Third-party materials retain their applicable terms. Reproduction requires obtaining the original dataset under its applicable terms. The reported results use archived metrics and the specified experimental perturbations. The additional paired E15 sensitivity analysis is available at \texttt{validation/paired\_e15\_sensitivity.py} and uses the archived E13 and E14 path summaries; it does not require raw predictions or model training.

The full E10 prediction-verification report records complete coverage of the expected prediction grid and per-file checksums. The report filename is \texttt{e10\_prediction\_verification.json}. The hosted archive-validation workflow and score-level audit may provide complementary evidence, although neither constitutes independent retraining; E14 supplies a separate synthetic validation benchmark.

\section{AI assistance disclosure}

Generative AI tools (ChatGPT and Jenni AI) assisted with manuscript drafting and language editing, with debugging of analysis scripts, and with running the follow-up notebooks in a local environment; the original experiments were executed by the author. "AI-assisted local execution" therefore refers to drafting, debugging and running of the follow-up stages E09--E15, not to autonomous generation of results: each follow-up run is tied to the archived outputs and audit records described under Integrity checks, and the author reviewed those records against the reported values.

\appendix
\section{Reproduction details}

Input SHA-256 (shown in two 32-character segments, concatenate without whitespace):

\noindent\texttt{7bf10a37ce07e72e14c1b09e5efee3d2}\\
\noindent\texttt{7261baff4facc7da767b0474dcf9b809}\\
The complete digest is the value recorded at data load and carried unchanged into all four run manifests, so it is the canonical identifier for the input used here. It was not independently recomputed from the raw files while this section was written, so it documents provenance rather than constituting a re-verified checksum; a reader can recompute it from the public CSV with a standard SHA-256 tool and compare it with this value. The first stage retains the following 29 predictors: income; name/email similarity; previous and current address months; customer age; days since request; intended balance amount; payment type; ZIP count (4 weeks); velocity (6 hours, 24 hours, and 4 weeks); bank branch count (8 weeks); date-of-birth distinct emails (4 weeks); employment status; credit risk score; free email indicator; housing status; home and mobile phone validity; bank months; other cards indicator; proposed credit limit; foreign request; source; session length; device OS; keep-alive session; device distinct emails (8 weeks). Exact column names are in the archived \texttt{feature\_audit.csv} and \texttt{dataset\_summary.json}. The four manifests specify run parameters; their shared checksum appears to identify the same input. Original fit times averaged across the three seeds are about 10.50 s before deployment. The E10 model floors, stress seed and per-month mask digests may allow the follow-ups to be replayed without numerical threshold tuning on deployment labels. E11 uses the same floor calibration and an availability margin of 0.10 over development missingness; its full scenario specification and detailed decision records are archived. The original average-precision (AP) bootstrap file contains eight intervals even though its auto-generated summary markdown displayed an empty uncertainty table; Table 4 uses the CSV directly.

\end{document}